\documentclass[final,5p,times,twocolumn,nopreprintline]{elsarticle}

\usepackage[T1]{fontenc}
\usepackage[utf8]{inputenc}
\usepackage{amsmath}
\usepackage{graphicx}
\usepackage{booktabs}
\usepackage{array}
\usepackage{enumerate}
\usepackage{textcomp}
\usepackage{microtype}
\usepackage[labelsep=period,font=footnotesize]{caption}
\usepackage{url}
\usepackage[colorlinks=true,allcolors=blue]{hyperref}

\biboptions{numbers,sort&compress}
\hypersetup{pdftitle={A two-finger harvesting end-effector with belt-driven active surfaces for in-hand reorientation and continuous transfer of fruit: design analysis and laboratory proof of concept},pdfauthor={Ashan M. Kariyapperuma, Hussein Gharakhani, Sree Kalyan Patiballa, Dong Chen}}

\begin{document}

\begin{frontmatter}

\title{A two-finger harvesting end-effector with belt-driven active surfaces for in-hand reorientation and continuous transfer of fruit: design analysis and laboratory proof of concept}

\author[msu]{Ashan M. Kariyapperuma\corref{cor1}}
\ead{am5163@msstate.edu}
\author[msu]{Hussein Gharakhani}
\author[ua]{Sree Kalyan Patiballa}
\author[msu]{Dong Chen}
\cortext[cor1]{Corresponding author.}

\affiliation[msu]{organization={Department of Agricultural and Biological Engineering, Mississippi State University}, city={Starkville}, state={MS}, postcode={39762}, country={USA}}
\affiliation[ua]{organization={Department of Mechanical Engineering, University of Alabama}, city={Tuscaloosa}, state={AL}, postcode={35406}, country={USA}}

\begin{abstract}
Most fruit harvesting end-effectors hold the fruit on static contact surfaces, so the arm must return to a release point after each detachment. This study presents a belt-type two-finger end-effector whose actively driven finger surfaces grip the fruit, reorient it in the hand and carry it out of the end-effector after detachment. A design analysis sized the finger opening for 51 to 95~mm fruit, bounded the contact distance between a published apple tissue force limit and the friction needed to twist off the smallest fruit, and related belt motion to fruit transfer and rotation. The end-effector, mounted on a three-axis linear arm, was evaluated in three laboratory tests. In grip tests on 42 apples and tomatoes of six types, every fruit was held through detachment and transfer at its stable gripping angle, which decreased linearly with diameter and remained at or above the predicted first-contact angle. Opposite belt motion corrected initial orientation deviations of 10\textdegree{} to 30\textdegree{} in the held fruit with an effective slip factor of 0.91, leaving a mean absolute final deviation of 1.9\textdegree{}, whereas wrist rotation aligned the end-effector with the fruit before gripping to within 0.8\textdegree{} on average. In a canopy test with camera-based localization, continuous pick-and-transfer reduced the time for five fruits by 35.0 $\pm$ 1.7\% compared with pick-and-place, and 47 of 50 picking attempts succeeded. These results demonstrate, as a laboratory proof of concept, that a single belt-driven mechanism can combine grasping, in-hand reorientation and continuous fruit transfer, with dimensions set by design relations.
\end{abstract}


\end{frontmatter}

\section{Introduction}
\label{sec:introduction}

\begin{figure}[t]
\centering
\includegraphics[width=\columnwidth]{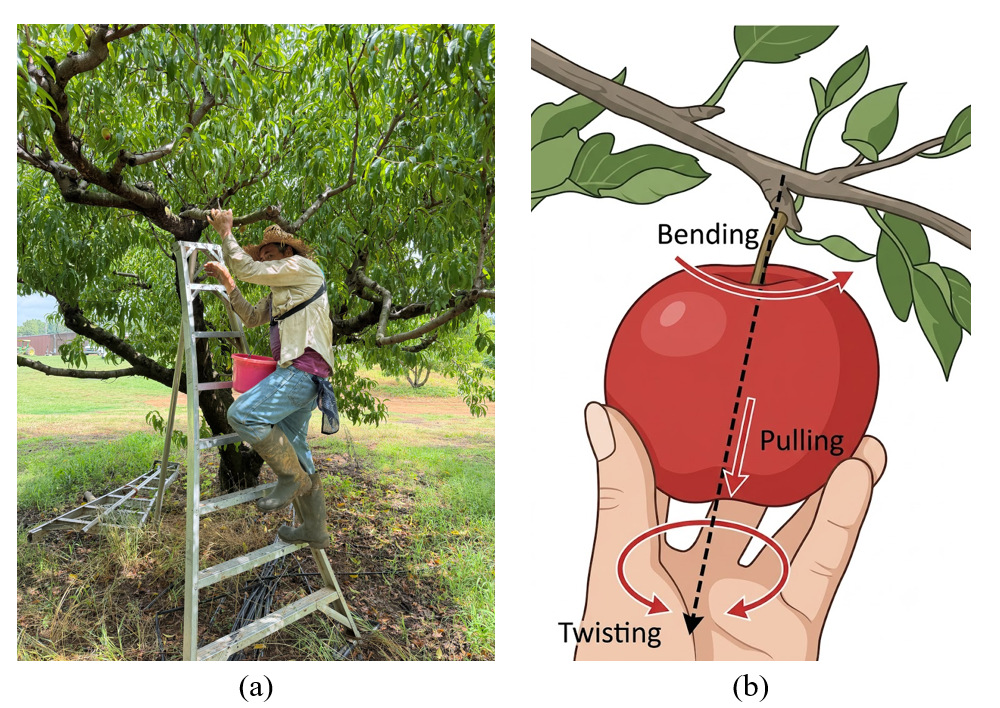}
\caption{Manual fruit harvesting: (a) a worker on a ladder harvesting fruit in an orchard and (b) the three primary detachment motions applied by hand: bending, pulling and twisting.}
\label{fig:manual}
\end{figure}

Fresh fruit harvesting remains one of the most labor-intensive operations in horticulture. In the United States, labor and harvest together account for more than one-third of the production costs of many fruit crops, and shortages of workers at critical times can force growers to delay harvesting or leave fruit in the field~\cite{ref1}. Manual picking is also physically demanding, since workers climb ladders, reach overhead and carry loaded picking bags of up to about 20~kg between the tree and the bin (Fig.~\ref{fig:manual}a)~\cite{ref2}. At the same time, the share of the workforce employed in agriculture continues to decline~\cite{ref3}. These pressures have made the mechanization of fresh fruit harvesting a priority, yet mass harvesting methods such as shake-and-catch still cause bruising levels that are unacceptable for the fresh market, which leaves selective robotic harvesting as the main route to automation for high-value fruit~\cite{ref4}.

In a harvesting robot, the arm positions the end-effector in the canopy, whereas the end-effector performs the gripping, detachment and handling of the fruit, so its design largely determines what the whole system can do~\cite{ref5,ref6}. Despite steady progress, harvesting robots have not yet reached commercial use, and reviews consistently identify low throughput, limited reliability and high cost as the main barriers~\cite{ref4}. Part of the throughput problem lies in how the fruit is handled after detachment. In most systems the end-effector holds the fruit with static contact surfaces, and after each pick the arm must leave the canopy, travel to a container, release the fruit and return before the next target can be approached~\cite{ref6}. This return trip carries a considerable time cost, since a system in which the detached fruit was caught by a tube placed beneath it and guided to the container, rather than carried there by the arm, was reported to need only half the average picking time of a pick-and-place cycle~\cite{ref7}.

A wide range of end-effectors has been proposed to address grasping and detachment, and their limitations become clearer when they are grouped by how they hold and remove the fruit. Multi-finger grippers made of compliant materials adapt to different fruit sizes and detach the fruit by pulling or by combined pulling and rotation~\cite{ref8,ref9,ref10}, while rotational grippers twist the fruit about its stem to lower the force needed for detachment~\cite{ref11,ref12}. Cutting end-effectors sever the peduncle and suit fruit with strong stems~\cite{ref13,ref14}, bend-and-pull designs concentrate stress at the abscission layer~\cite{ref15,ref16}, and suction-based systems attach to the fruit surface with negative pressure~\cite{ref13,ref17,ref18}. Soft pneumatic grippers wrap conformally around the fruit~\cite{ref19,ref20,ref21}, and hybrid designs combine two holding methods, such as suction and fingers, to cope with occlusion and clutter in the canopy~\cite{ref17,ref22,ref23,ref24}. Among them, finger-type mechanisms most closely reproduce the grip, rotation and pull of a human picker~\cite{ref9,ref12}, and two- and three-finger designs are the most widely used because they are light and simple to control~\cite{ref7,ref25}. Across all of these categories, however, the contact surfaces are passive once the grip is closed. The end-effector can hold the fruit, and in some designs rotate it together with the whole end-effector, but it cannot move the fruit relative to the fingers, so neither the orientation of the held fruit nor its path out of the end-effector can be controlled by the gripper itself. Fruit orientation matters for detachment, because the force needed to separate the fruit changes with the angle between the fruit and its stem~\cite{ref26}, and current systems therefore estimate the fruit pose with vision and adjust the approach of the whole arm before grasping~\cite{ref27,ref28}.

Outside agriculture, grippers with actively driven contact surfaces have shown how a held object can be moved relative to the fingers. By driving belts or rollers at the fingertips, such grippers can translate and rotate a grasped object without breaking contact, which conventional fingers can only achieve through finger gaiting~\cite{ref29,ref30}. Roller-based graspers have demonstrated controlled rotation of objects held at the fingertips~\cite{ref29,ref31}, belt-augmented compliant fingers have combined a stable power grasp with in-hand manipulation~\cite{ref30}, and deployable tape-spring fingers have used their own surfaces to roll objects within the grasp~\cite{ref32}. These designs were developed for general-purpose manipulation, however, and their use on fruit has been limited to demonstrations~\cite{ref32}, whereas in harvesting the same surfaces must also keep the contact force within limits suitable for fruit, transmit the torque needed for detachment and move the fruit out of the end-effector after picking.

Placing fruit reorientation and transfer in the end-effector also changes what is required of the arm. When the end-effector can reorient and transfer the fruit by itself, the arm only needs to position it, and a simple arm with three linear axes becomes sufficient. Cartesian arms, the standard form of such arms with three perpendicular axes, offer repeatable motion and simple kinematics~\cite{ref33}, have been used successfully for kiwifruit and strawberry harvesting~\cite{ref34,ref35}, and avoid the motion planning and computational demands that articulated arms bring to canopy operation~\cite{ref36,ref37}. A dexterous end-effector on a simple linear-axis arm is therefore a practical combination, provided that the end-effector can be designed systematically rather than by trial and error.

The gap addressed in this study is therefore the lack of a harvesting end-effector whose contact surfaces are actively driven, so that one mechanism can grip the fruit, reorient it in the hand and transfer it continuously out of the end-effector without returning the arm to a container. The objectives of this research are as follows: (1) to design a belt-type two-finger end-effector that grips, reorients and transfers the fruit with the same driven surfaces, and to determine its finger geometry, actuator requirements and belt drive from the fruit size range, a published gripping force limit and the torque required for detachment; and (2) to evaluate the end-effector in laboratory tests of its grip stability on fruit of different types and sizes, the accuracy of wrist alignment before gripping and belt-driven reorientation after gripping, and the picking time of continuous pick-and-transfer compared with conventional pick-and-place operation on the same fruit layouts in a canopy.

\section{Materials and methods}
\label{sec:methods}

\subsection{Design requirements and working principle}
\label{sec:requirements}

The end-effector was designed for apples and tomatoes with diameters from 51 to 95~mm and masses from 69 to 311~g, a range covered by the four apple cultivars (Gala, Granny Smith, Golden Delicious and Rockit) and two tomato types (Vine and Beefsteak) used in the tests. Within this range, the end-effector was required to perform four functions without mechanical reconfiguration: align with and grip fruit of different sizes, correct its orientation while holding it, detach the fruit and transfer it out of the end-effector, where the fruit can be deposited into a transfer hose that carries it to a collection container while the arm moves directly to the next fruit. When fruit is harvested by hand, workers detach it from the branch by bending, pulling, twisting or a combination of these motions (Fig.~\ref{fig:manual}b). The force needed for detachment differs from fruit to fruit, so an end-effector has to be designed for a value that is high enough to detach most of them. Lu et al.~\cite{ref38} measured this requirement in field tests on three apple cultivars, Gala, Golden Delicious and Red Delicious, and estimated that 95\% of the apples can be detached with either a straight pulling force of 28.3~N or a twisting torque of 0.257~N$\cdot$m. When a gripped fruit is twisted, the torque reaches it through friction on its surface, at a distance of one fruit radius from the axis of rotation. Dividing the detachment torque by the fruit radius gives the total friction force needed at the fruit surface, which is 10.1~N for a 51~mm fruit and 5.4~N for a 95~mm fruit, or about one third to one fifth of the pulling force. Twisting was therefore chosen as the detachment action, as the force that must be transmitted by friction is much smaller than in straight pulling.

\begin{figure*}[t]
\centering
\includegraphics[width=0.88\textwidth]{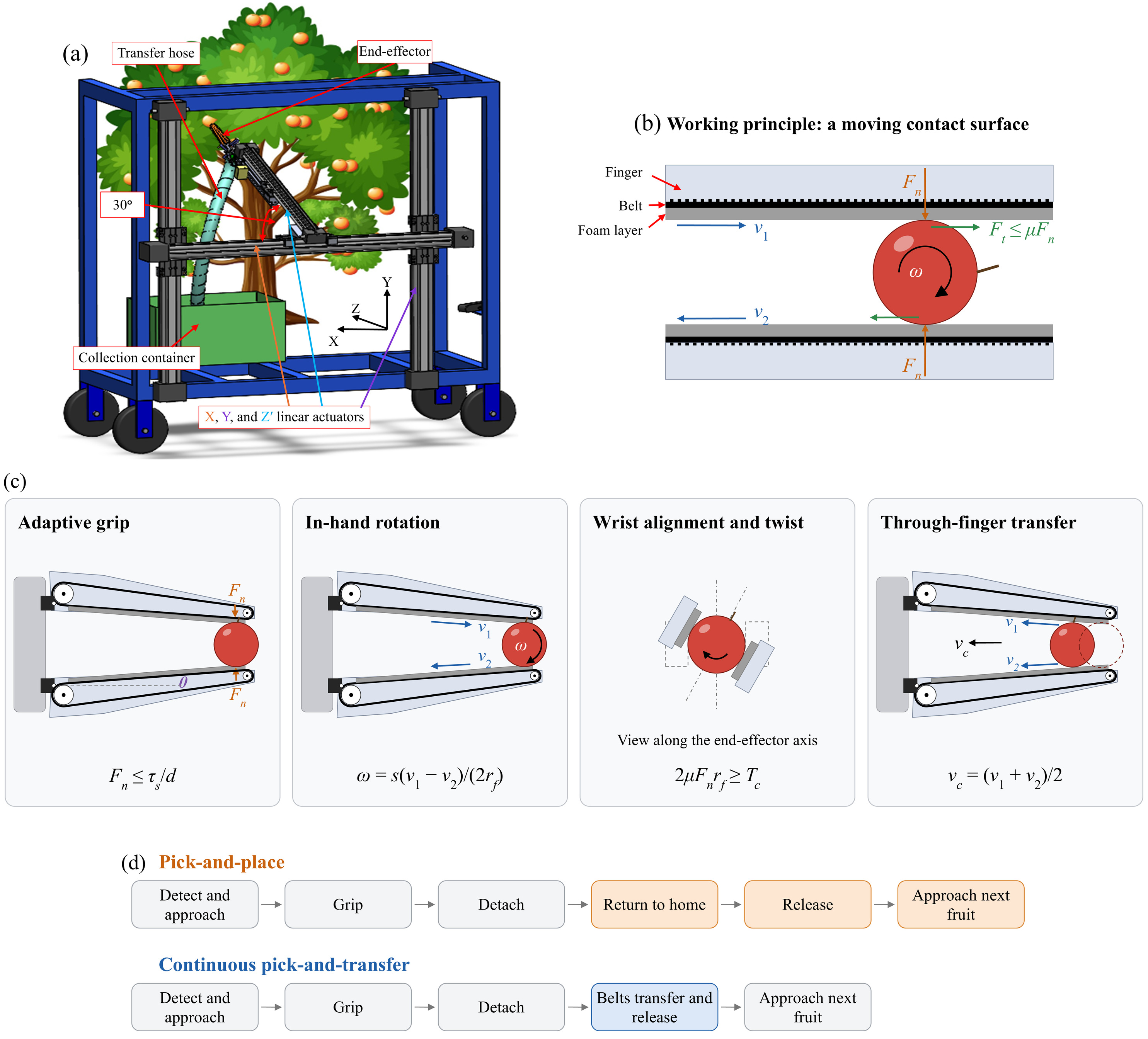}
\caption{Concept of the belt-type end-effector. (a) Harvesting platform with the proposed transfer hose and collection container. (b) Working principle of the belt-driven contact surface. (c) Functions of the end-effector. (d) Pick-and-place and continuous pick-and-transfer cycles.}
\label{fig:concept}
\end{figure*}

Gripping, reorienting, detaching and transferring the fruit with one mechanism requires a contact surface that can move relative to the fruit while holding it. In the present end-effector, this surface is a belt driven along each finger, and the end-effector is mounted on a three-axis linear arm, which only positions it at the fruit (Fig.~\ref{fig:concept}a). Two opposed fingers were chosen because this is the simplest arrangement in which active surfaces can both hold a fruit and turn it. Their contacts press on opposite sides of the fruit, so the normal forces balance, and when the fruit rotates, both belt surfaces move with its skin rather than against it. A third contact would either slide against the rotating skin, if its surface were passive, or need its own drive matched to the local surface speed of the fruit. Between the two fingers, an open channel also remains, along which the held fruit can be carried out of the end-effector. Each finger carries a loop of belt covered with a foam layer, and the two belts are driven independently at surface speeds $v_{1}$ and $v_{2}$ (Fig.~\ref{fig:concept}b). When the fingers close, each presses on the fruit with a normal force $F_{n}$, and the moving belt can then drag the fruit surface with a tangential friction force $F_{t}$ of up to $\mu F_{n}$, where $\mu$ is the friction coefficient between the foam and the fruit. As long as this friction holds, the velocity $v_{c}$ and angular velocity $\omega$ of the fruit are set by the two belt speeds, so that equal speeds translate the fruit along the fingers, whereas opposite speeds rotate it in place. These belt motions, together with the finger servos and a stepper motor that rotates the entire end-effector about its own axis, provide the four functions shown in Fig.~\ref{fig:concept}c. Closing each finger with its own servo allows the grip to adapt to the fruit size, opposite belt speeds correct the orientation of the held fruit, and rotation of the end-effector aligns the fingers with the fruit before gripping and detaches the fruit by twisting once it is held. After detachment, the same belts carry the fruit along the fingers and release it through the opening between the finger bases, where the transfer hose can be attached, and the relation shown with each function in Fig.~\ref{fig:concept}c is derived in Section~\ref{sec:analysis}. Transferring the fruit through the fingers also changes the picking cycle (Fig.~\ref{fig:concept}d). In a conventional pick-and-place cycle, the arm returns to its home position after each detachment to release the fruit before approaching the next target, whereas in the continuous pick-and-transfer cycle the belts carry the detached fruit along the fingers and release it through the opening between the finger bases, after which the arm moves directly to the next fruit. The return and release steps are therefore removed from every cycle, and the time saved by removing them was measured in the canopy test described in Section~\ref{sec:canopymethod}.

\subsection{Design analysis of the finger and belt mechanism}
\label{sec:analysis}

\begin{figure*}[t]
\centering
\includegraphics[width=\textwidth]{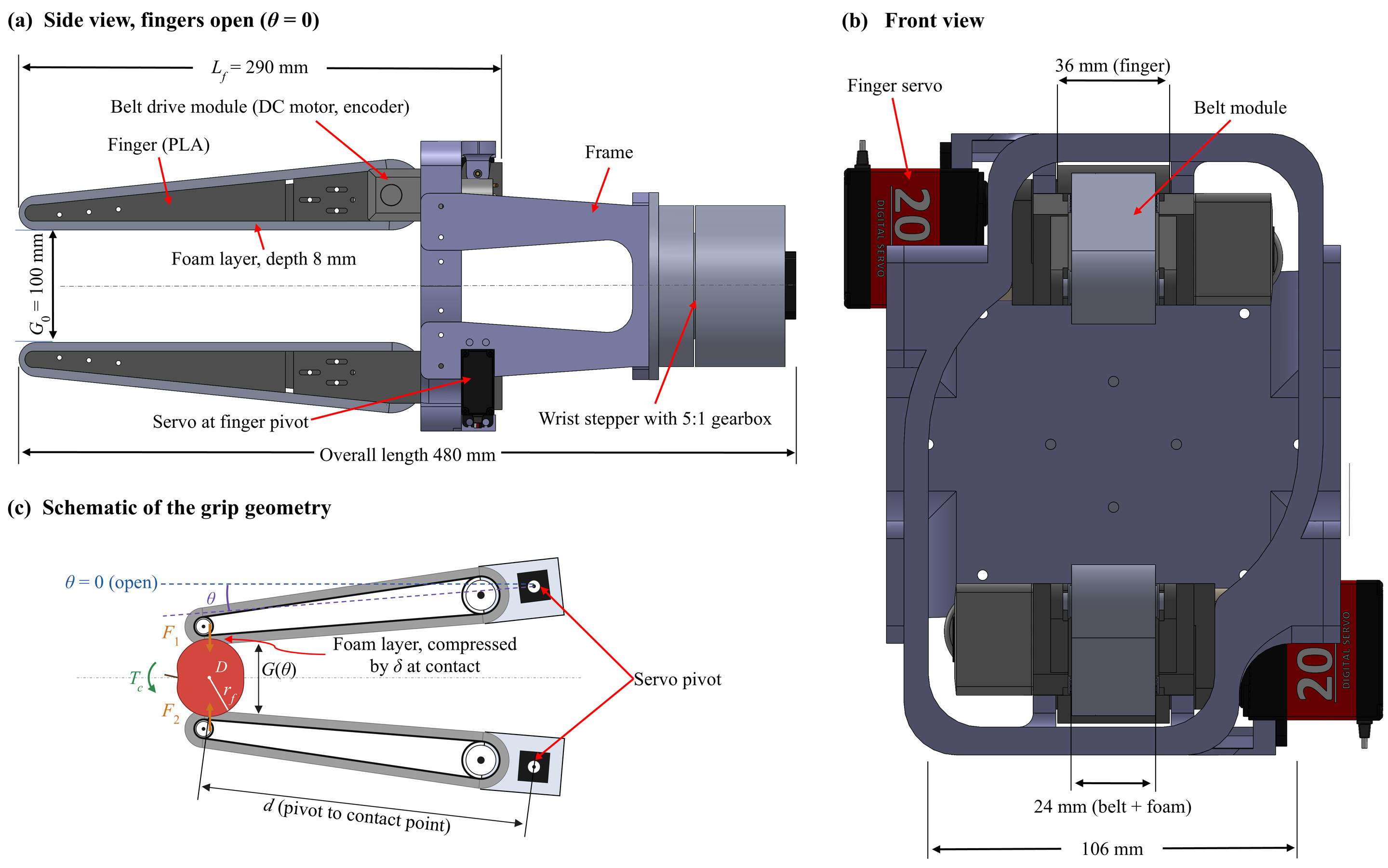}
\caption{Geometry of the end-effector. (a) Side view with the fingers open. (b) Front view. (c) Schematic of the grip geometry.}
\label{fig:geometry}
\end{figure*}

The working principle described in Section~\ref{sec:requirements} places three demands on a single pair of fingers. Specifically, the opening must accommodate the largest target fruit, the contact force must hold and twist the fruit without exceeding an allowable gripping force, and the belt surfaces must move the fruit at a useful speed and with fine angular resolution. Each of these demands can be written as a relation between the finger geometry, the actuator ratings and the fruit properties, and together the relations set the main dimensions adopted for the prototype. In the analysis, the fruit is treated as a sphere of diameter $D$, radius $r_{f} = D/2$ and mass $m$, with the target range of 51 to 95~mm and 69 to 311~g taken from the fruit tested in this study. The main dimensions of the finger and belt module are shown in Fig.~\ref{fig:geometry}a and b, and the notation used in the following analysis is defined in Fig.~\ref{fig:geometry}c, while Fig.~\ref{fig:limits} shows how the contact distance is limited by the gripping force and the friction needed for detachment.

\subsubsection{Finger opening and closing geometry}
\label{sec:opening}

Each finger pivots about the shaft of its own servo motor, which is located at mid-height of the finger base (Fig.~\ref{fig:geometry}c). In the open position, the two foam-covered belt surfaces are parallel and separated by an opening gap $G_{0}$. To enclose a fruit without first pushing it aside, this gap must exceed the largest target diameter $D_{\max}$ by a clearance $c$:
\begin{equation}
G_{0} \geq D_{\max} + c
\label{eq:gap-min}
\end{equation}

With $D_{\max}$ = 95~mm and $G_{0}$ = 100~mm, the prototype leaves a clearance of 5~mm. Closing rotates each finger toward the center line by an angle $\theta$, so that the fingers are no longer parallel and the gap between them decreases toward the tips. A fruit between the fingers is therefore touched where the gap equals its diameter, and the position of this point depends on how far the end-effector advances over the fruit before closing, and in all grips of this study the fruit was positioned between the distal ends of the fingers. At a contact distance $d$, measured along the finger from the servo pivot to the contact point (Fig.~\ref{fig:geometry}c), the gap is
\begin{equation}
G(\theta) = G_{0} - 2d\sin\theta
\label{eq:gap}
\end{equation}
so that both surfaces first touch a fruit of diameter $D$ at the contact angle
\begin{equation}
\theta_{c} = \arcsin\left( \frac{G_{0} - D}{2d} \right)
\label{eq:contact-angle}
\end{equation}

Contact alone, however, does not produce a stable grip. Further closing after first contact compresses the 8~mm foam layer on each belt by a depth $\delta$, and the angle at which the fruit is finally held becomes
\begin{equation}
\theta_{s} = \arcsin\left( \frac{G_{0} - D + 2\delta}{2d} \right)
\label{eq:stable-angle}
\end{equation}

If the foam behaves as a linear spring of stiffness $k$ per finger, the normal force at each contact is $F_{n} = k\delta$. This force cannot exceed what the servo torque $\tau_{s}$ can deliver at the contact point:
\begin{equation}
F_{n} = k\delta \leq \frac{\tau_{s}}{d}
\label{eq:normal-force}
\end{equation}

Equations \eqref{eq:stable-angle} and \eqref{eq:normal-force} connect the commanded finger angle to the normal force on the fruit, and they are used in Section~\ref{sec:gripresults} to interpret the measured stable gripping angles. Because the largest available force $\tau_{s}/d$ falls as the contact moves toward the tips, the contact distance is the main design variable of the finger, and its admissible range is derived in the next two sections.

\subsubsection{Contact force limit and minimum contact distance}
\label{sec:forcelimit}

The upper bound in Eq.~\eqref{eq:normal-force} is also the largest force that a finger can apply to the fruit, so it must remain below an allowable gripping force. Chen et al.~~\cite{ref39} found that excised apple pericarp samples began to deform plastically at a compressive force of 15.35~N, and taking this value as the force limit $F_{b}$ gives a lower bound on the contact distance:
\begin{equation}
d \geq \frac{\tau_{s}}{F_{b}}
\label{eq:dmin}
\end{equation}

With the rated servo torque $\tau_{s}$ = 1.864~N$\cdot$m and $F_{b}$ = 15.35~N, Eq.~\eqref{eq:dmin} requires the contact to lie at least 121~mm from the pivot. Since each finger is driven by its own servo, this bound holds for each contact separately, and an asymmetric grip, in which one finger closes further than the other, cannot raise either contact force above $\tau_{s}/d$. A longer finger lowers the contact force further, but it also reduces the friction available for twisting, which sets the maximum contact distance derived in Section~\ref{sec:friction}.

\subsubsection{Friction requirement and selection of the finger length}
\label{sec:friction}

While the force limit restricts how hard the fingers may press, twisting the fruit off its stem with the wrist requires the two contacts to transmit the detachment torque to the fruit through friction alone. At each contact, the tangential friction force $F_{t}$ that the foam can exert on the fruit is limited to $\mu$ times the normal force, where $\mu$ is the coefficient of friction between the foam surface and the fruit. The normal forces $F_{1}$ and $F_{2}$ at the two contacts point toward the end-effector axis, so the normal forces themselves produce no torque about this axis. The friction forces, in contrast, act along the fruit surface at a distance of one fruit radius $r_{f}$ from the axis, and the friction at both contacts turns the fruit in the same direction. Lu et al.~\cite{ref38} measured the torque needed to detach apples in orchard trials on three cultivars, applying it about an axis perpendicular to the stem--calyx axis, and found that 0.257~N$\cdot$m detached 95\% of the fruit, so this value is adopted here as an estimate of the critical torque $T_{c}$. Treating the wrist rotation as quasi-static, the fruit is twisted off without slipping in the grip (Fig.~\ref{fig:concept}c, wrist alignment and twist) if the total friction torque is at least $T_{c}$:
\begin{equation}
\mu\,\left( F_{1} + F_{2} \right)\, r_{f} \geq T_{c}
\label{eq:twist}
\end{equation}

Twisting the fruit off also requires the wrist drive to supply at least $T_{c}$, and the stepper, with a 5:1 gearbox and a rated holding torque of $\tau_{w} = 1.80~\mathrm{N{\cdot}m}$, provides about seven times this value, so successful detachment depends on the friction condition in Eq.~\eqref{eq:twist}. Once the end-effector has rotated, the weight of a detached fruit acts along the contact surfaces, and the same contacts must also hold the fruit against gravity, which in the worst case requires
\begin{equation}
\mu\,\left( F_{1} + F_{2} \right) \geq mg
\label{eq:hold}
\end{equation}
where $m$ is the fruit mass and $g$ is the gravitational acceleration. Equations \eqref{eq:twist} and \eqref{eq:hold} are written for unequal contact forces, so they also cover grips in which the fingers do not close symmetrically. For a symmetric grip at full servo torque, $F_{1} = F_{2} = \tau_{s}/d$. Combining Eqs.~\eqref{eq:dmin} and \eqref{eq:twist} under this condition gives a window for the contact distance within which the finger can twist a fruit of radius $r_{f}$ without exceeding the gripping force limit:
\begin{equation}
\frac{\tau_{s}}{F_{b}} \leq d \leq \frac{2\mu\, r_{f}\,\tau_{s}}{T_{c}}
\label{eq:window}
\end{equation}

Evaluating this window requires the friction coefficient between the foam and the fruit surface, which was measured with a tilt test. In each trial, a sample of the fruit surface was placed on a strip of the same foam, and the strip was tilted slowly until the sample began to slide, at which point the tilt angle $\theta$ was read with the digital angle gauge. Over ten trials, this gave a mean friction coefficient of $\mu$ = tan $\theta$ = 0.76 $\pm$ 0.01 (mean $\pm$ SD). Substituting this value and the radius of the smallest fruit ($r_{f}$ = 25.5~mm) into Eq.~\eqref{eq:window} bounds the contact distance between 121 and 281~mm, and any distance within this range allows that fruit to be twisted without exceeding the force limit. Because a longer distance lowers the largest normal force that the servo can apply, the contact distance was set at the upper bound of 281~mm, where each finger presses on the fruit with at most 6.63~N, or 43\% of $F_{b}$, which gives a safety factor of 2.3 against this limit. Since this distance is measured from the servo pivot, which lies 9~mm inside the base end of the finger to leave room for the mounting on the servo shaft, the overall finger length is $L_{f} = 290~\mathrm{mm}$.

\begin{figure*}[t]
\centering
\includegraphics[width=0.83\textwidth]{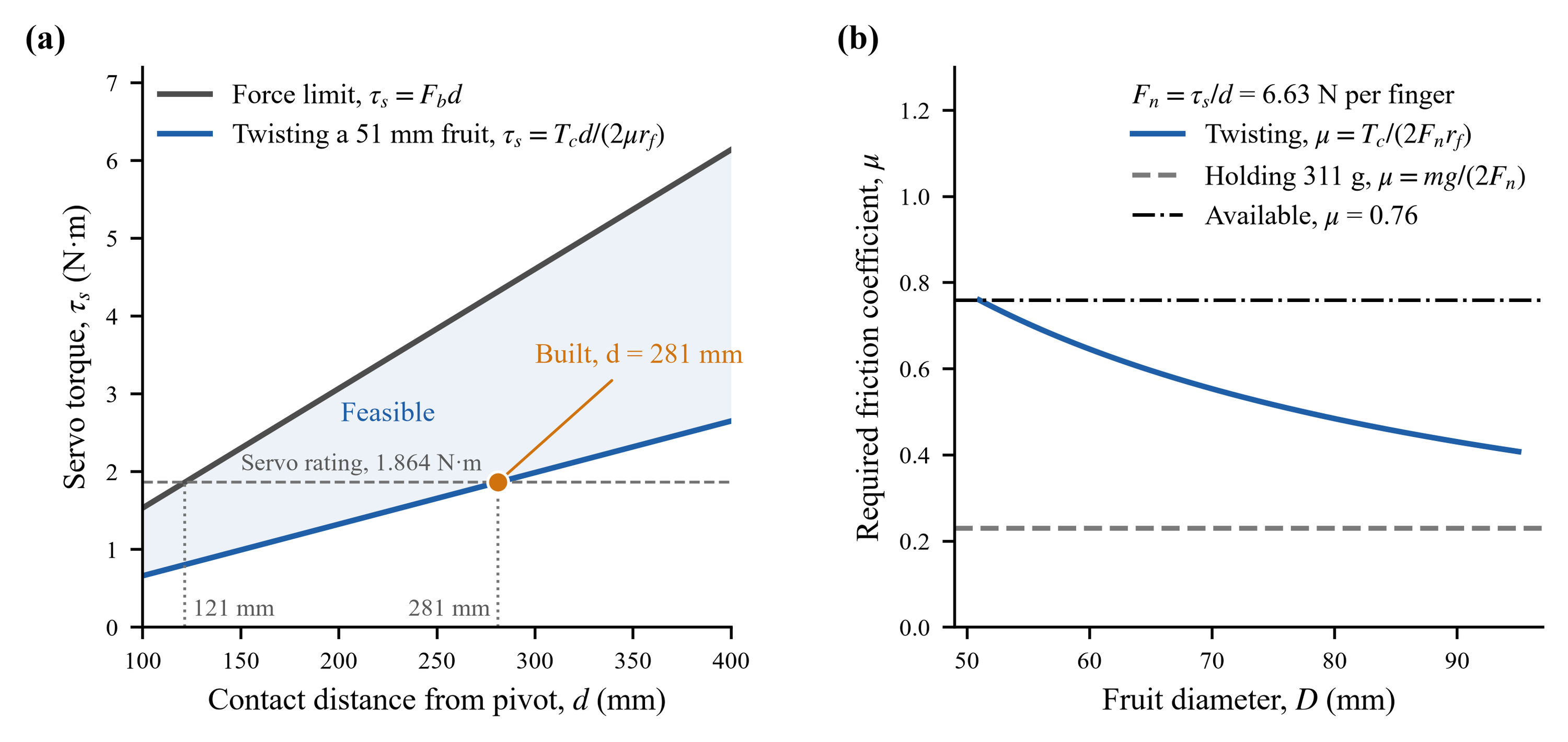}
\caption{Effect of servo torque and fruit size on the design limits. (a) Contact distance window, Eq.~\eqref{eq:window}, for different servo torques, with the built design marked. (b) Friction coefficient required for twisting the fruit off, Eq.~\eqref{eq:twist}, and holding it, Eq.~\eqref{eq:hold}, against the available foam--fruit friction coefficient of 0.76.}
\label{fig:limits}
\end{figure*}

Fig.~\ref{fig:limits}a shows this window in terms of servo torque. Above the upper line, the servo would press on the fruit harder than $F_{b}$, whereas below the lower line, the friction would be too small for the wrist to twist off the smallest fruit (51~mm), which needs the most friction. Any design between the two lines therefore satisfies both the gripping force limit and the friction requirement for detachment. With its rated torque of 1.864~N$\cdot$m at $d$ = 281~mm, the built servo lies on the lower line and well below the force limit, so the present design has no friction margin for fruit smaller than 51~mm.

Fig.~\ref{fig:limits}b compares the friction coefficients required for twisting the fruit off with the wrist and for holding it after detachment with the measured value over the whole size range, at the maximum normal force of the built finger, $F_{n}$ = 6.63~N. While the stem is still attached, the contacts must transmit the detachment torque, and the friction coefficient needed for this falls from 0.76 for a 51~mm fruit to 0.41 for a 95~mm fruit, because the friction forces act farther from the axis of rotation on a larger fruit. After detachment, the contacts must instead carry the weight of the fruit, and even the heaviest fruit of 311~g needs a friction coefficient of only 0.23. Twisting is therefore more demanding than holding for every fruit size, and the friction it requires is highest for the smallest fruit. The measured coefficient of 0.76 just meets the twisting for detachment requirement at 51~mm and exceeds it for larger fruit, with about 1.9 times the required friction torque available at 95~mm. Any loss of friction at the contact would therefore first affect the twisting for detachment of small fruit, an operating limit discussed further in Section~\ref{sec:failures}.

\subsubsection{Contact pressure and selection of the finger width}
\label{sec:width}

The friction analysis in Section~\ref{sec:friction} sets the length of the finger but not the width, because the friction force does not depend on the area over which the normal force acts. The width instead determines the contact pressure on the fruit. A narrow finger concentrates the normal force on a small area and makes bruising more likely, whereas a wide finger is harder to insert between neighboring fruit and branches. In the present design, the gripping surface of each finger is made up of 6~mm wide timing belts running side by side, so selecting the width means selecting the number of belts.

To find how many belts are needed, the contact between the fruit and the foam was analyzed with a finite element model for two to five belts, which give widths of 12, 18, 24 and 30~mm. The largest (95~mm) and the smallest (51~mm) fruit were each pressed into the 8~mm foam layer with the maximum normal force $F_{n}$ = 6.63~N. The foam was modeled as a linear elastic layer, with an elastic modulus taken as 100~kPa, a typical value for soft sponge rubber, and an assumed Poisson's ratio of 0.2. Compared with the foam, the finger and the fruit deform very little, as finite element models of apple use an elastic modulus of about 2.36~MPa~\cite{ref40}, so both were treated as rigid. The model was implemented in Python and verified against SolidWorks Simulation, with a difference in peak pressure of less than 1\%.

\begin{figure}[t]
\centering
\includegraphics[width=\columnwidth]{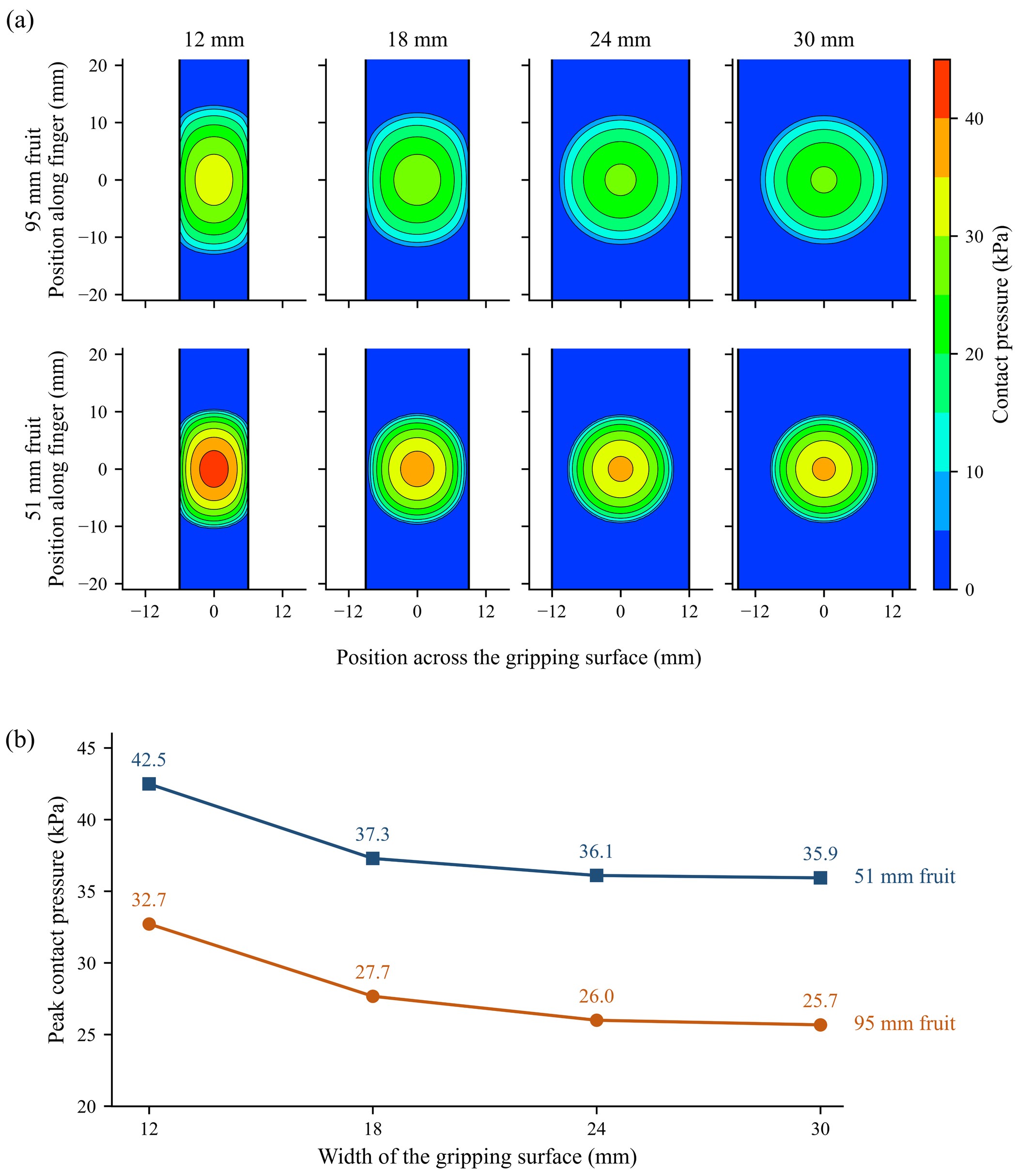}
\caption{Effect of the gripping surface width on the contact pressure at a normal force of 6.63~N. (a) Pressure distribution on the 95~mm and 51~mm fruit, with black lines marking the edges of the surface. (b) Peak contact pressure on each fruit size for widths of 12 to 30~mm, corresponding to two to five belts.}
\label{fig:width}
\end{figure}

The calculated pressure distributions are shown in Fig.~\ref{fig:width}a, where the black lines mark the edges of the gripping surface. With two belts, the contact area was cut off at both edges for both fruit sizes, so the force was carried by a smaller area, whereas with four belts the whole contact area fitted within the surface. The peak pressure of each distribution is plotted against the width in Fig.~\ref{fig:width}b. For the 95~mm fruit, the peak pressure fell by 15\% with a third belt and by a further 6\% with a fourth belt, but a fifth belt gave a reduction of only 1\%. The 51~mm fruit followed the same trend at higher pressures, because the smaller radius concentrates the force on a smaller area. Four belts were therefore kept, which gives a contact width of 24~mm. The finger body extends 6~mm beyond the belts on each side to support the pulley shafts, so the overall finger width is 36~mm (Fig.~\ref{fig:geometry}b).

At this width, the peak pressure was 26.0~kPa on the 95~mm fruit and 36.1~kPa on the 51~mm fruit. Both values can be compared with the allowable gripping force $F_{b}$ = 15.35~N adopted in Section~\ref{sec:forcelimit}, which Chen et al.~\cite{ref39} measured on apple samples of 10 $\times$ 10 $\times$ 20~mm. Even on the largest face of the sample, this force corresponds to a mean pressure of about 77~kPa, more than twice the highest calculated value. Wang et al.~\cite{ref40} also found no bruising at the edge of the contact area in compressed apples where the contact pressure was below 100~kPa. The contact pressure at a width of 24~mm is therefore well below both values, even when the two fingers press with unequal forces, because neither finger can exceed the 6.63~N used in the model.

\subsubsection{Contact kinematics and alignment with the fruit}
\label{sec:kinematics}

Once the fruit is held, the two belt motions introduced in Section~\ref{sec:requirements} provide the two manipulation modes of the end-effector, transfer and reorientation. The surface velocities $v_{1}$ for belt 1 and $v_{2}$ for belt 2 (Fig.~\ref{fig:concept}b) are both taken as positive toward the base of the fingers. An upper bound on the finger angle during holding follows from Eq.~\eqref{eq:stable-angle} for the smallest fruit with the 8~mm foam layer fully compressed, which gives 6.6\textdegree{}. Since the cosine of this angle differs from unity by less than 1\%, the two belt surfaces are treated as parallel, with contacts on opposite sides of the fruit a distance $2\, r_{f}$ apart. Under this assumption, the velocity of the fruit center $v_{c}$ and the angular velocity of the fruit $\omega$ then follow from the two belt velocities as
\begin{equation}
v_{c} = \frac{v_{1} + v_{2}}{2}
\label{eq:vc}
\end{equation}
\begin{equation}
\omega = s\,\frac{v_{1} - v_{2}}{2\, r_{f}}
\label{eq:omega}
\end{equation}
where the factor $s$ ($0 < s \leq 1$) accounts for partial slip between the foam and the fruit surface, with $s = 1$ for ideal rolling. Slip is included only in Eq.~\eqref{eq:omega}, because a small loss in translation only lengthens the transfer, whereas a loss in rotation leaves a residual orientation error. Equal belt velocities therefore move the fruit along the fingers without rotating it, which is the transfer mode (Fig.~\ref{fig:concept}c, through-finger transfer). In the reorientation mode, equal and opposite velocities turn the fruit about its center, which remains between the fingers (Fig.~\ref{fig:concept}c, in-hand rotation).

\begin{figure}[t]
\centering
\includegraphics[width=\columnwidth]{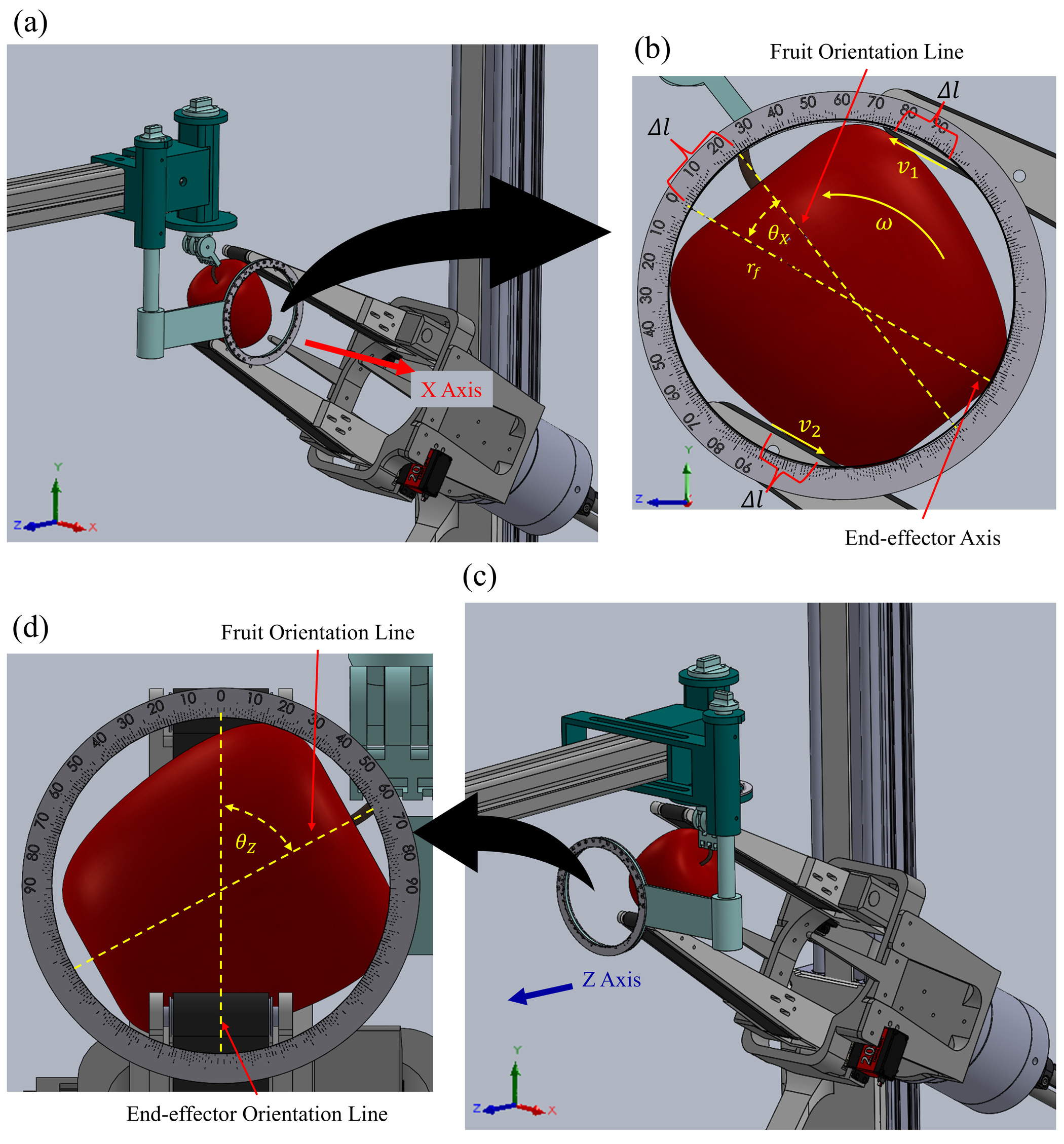}
\caption{Misalignment between the fruit and the end-effector. (a) End-effector approaching a fruit tilted about the X axis. (b) Side view showing the tilt $\theta_{X}$ and its correction by opposite belt displacements $\Delta l$. (c) End-effector approaching a fruit rotated about the Z axis. (d) Front view showing the angle $\theta_{Z}$ between the end-effector and fruit orientation lines before alignment.}
\label{fig:misalignment}
\end{figure}

The reorientation mode is needed because fruit on a tree do not all hang in the same orientation, so a fruit may be tilted or turned relative to the end-effector when the fingers reach it. The orientation of a fruit is described here by the fruit orientation line, which runs from the stem attachment to the calyx end. When the fruit leans forward or backward relative to the end-effector (Fig.~\ref{fig:misalignment}a), the fruit orientation line is tilted about the X axis of the arm, and the tilt angle $\theta_{X}$ is measured in the side view between the fruit orientation line and the end-effector axis (Fig.~\ref{fig:misalignment}b). When the fruit leans to the left or right (Fig.~\ref{fig:misalignment}c), the fruit orientation line is rotated about the Z axis, and the rotation angle $\theta_{Z}$ is measured in the front view between the fruit orientation line and the end-effector orientation line, which runs from one finger to the other (Fig.~\ref{fig:misalignment}d).

The forward or backward tilt $\theta_{X}$ cannot be removed by the wrist, because rotation of the end-effector about its own axis does not change the angle between the end-effector axis and the fruit orientation line. Instead, $\theta_{X}$ is corrected by the belts after the fruit has been gripped. Belts 1 and 2 touch the fruit on opposite sides in the side view, and when they move by equal displacements $\Delta l$ in opposite directions, the fruit turns about an axis parallel to X, while its center stays between the fingers and the stem bends to follow the rotation (Fig.~\ref{fig:misalignment}b). Integrating Eq.~\eqref{eq:omega} over the belt displacement gives the fruit rotation $\Delta\theta$, in radians, as
\begin{equation}
\Delta\theta = \frac{s\,\Delta l}{r_{f}}
\label{eq:dtheta}
\end{equation}

For ideal rolling, Eq.~\eqref{eq:dtheta} reduces to the arc-length relation $\Delta l = r_{f}\,\Delta\theta$. In practice, however, $s$ depends on the compliance of the foam, the contact force, the fruit surface and the resistance of the stem, so it cannot be predicted from the geometry and is estimated experimentally in Section~\ref{sec:orientresults}.

To correct a tilt of $\theta_{X}$, Eq.~\eqref{eq:dtheta} requires each belt to travel $\Delta l = r_{f}\,\theta_{X}/s$. Each belt is driven by a DC motor with a rotary encoder through a drive pulley of radius $r_{p}$, so the required belt travel can be commanded as a number of encoder counts. One encoder count moves a belt by $2\pi r_{p}/N_{\mathit{enc}}$, where $N_{\mathit{enc}}$ is the number of encoder counts per output revolution of the belt motor, so the encoder target for each belt motor is
\begin{equation}
c_{X} = \frac{r_{f}\,\theta_{X}\, N_{\mathit{enc}}}{2\pi\, r_{p}\, s}
\label{eq:encoder}
\end{equation}
with $\theta_{X}$ in radians. Apart from the slip factor, Eq.~\eqref{eq:encoder} depends only on the fruit radius and the constants of the belt drive, so the encoder target for any fruit in the target range follows from its diameter.

The left or right rotation $\theta_{Z}$, in contrast, is corrected by the wrist before the fingers close. The wrist turns the end-effector until the end-effector orientation line is perpendicular to the fruit orientation line (Fig.~\ref{fig:concept}c, wrist alignment and twist), so that the fingers close on opposite sides of the fruit and the grip is symmetric, as assumed in Eq.~\eqref{eq:window}. In the front view, the end-effector must therefore turn by $\theta_{\mathit{rZ}} = 90^{\circ} - \theta_{Z}$. The wrist, however, does not rotate about the Z axis but about the Z$^\prime$ axis, which is inclined at $\beta$ = 30\textdegree{} to the Z axis, so the wrist rotation $\theta_{\mathit{rZ}'}$ is not equal to the rotation $\theta_{\mathit{rZ}}$ seen from the front. Before the wrist turns, one finger lies directly above the other (Fig.~\ref{fig:misalignment}d), and the end-effector orientation line, which is perpendicular to the Z$^\prime$ axis, leans out of the front-view plane by the same angle $\beta$. The vertical component of the end-effector orientation line therefore appears shortened by a factor of $\cos\beta$ in the front view, whereas the horizontal component produced by the wrist rotation appears at its true length, which gives $\tan\theta_{\mathit{rZ}} = \tan\theta_{\mathit{rZ}'}/\cos\beta$. Solving for the wrist rotation gives the wrist command required for alignment as
\begin{equation}
\theta_{\mathit{rZ}'} = \arctan\left[ \cos\beta\ \tan\left( 90^{\circ} - \theta_{Z} \right) \right]
\label{eq:wrist}
\end{equation}
so that, for a fruit at $\theta_{Z}$ = 30\textdegree{}, the end-effector has to turn by 60\textdegree{} in the front view and the wrist by 56.3\textdegree{}.

Once the end-effector is aligned with the fruit and the fingers have closed, the belts touch the fruit on either side of the fruit orientation line. Opposite belt motion then turns the fruit mainly about its stem, so the belts can twist the fruit off while the end-effector remains still. The torque that the belts can transmit to the stem is limited by the friction condition of Eq.~\eqref{eq:twist}, as in twisting by the wrist, and after detachment, equal belt velocities transfer the fruit out of the end-effector.

\subsubsection{Belt drive speed and resolution}
\label{sec:beltdrive}

Both the transfer speed and the smallest rotation that the encoder can resolve depend on the belt drive. For a motor speed $n$ in rpm, the belt surface speed $v_{b}$ and the time $t_{\mathit{tr}}$ needed to carry a fruit along the finger length $L_{f}$ are
\begin{equation}
v_{b} = \frac{2\pi n\, r_{p}}{60}
\label{eq:beltspeed}
\end{equation}
\begin{equation}
t_{\mathit{tr}} = \frac{L_{f}}{v_{b}}
\label{eq:transfer}
\end{equation}
and, by Eq.~\eqref{eq:dtheta} with $s = 1$, one encoder count corresponds to a fruit rotation of
\begin{equation}
\Delta\theta_{\mathit{enc}} = \frac{2\pi\, r_{p}}{N_{\mathit{enc}}\, r_{f}}
\label{eq:resolution}
\end{equation}

With a nominal motor speed of 100~rpm, $r_{p}$ = 16~mm and $N_{\mathit{enc}}$ = 682, the belts run at about 0.17~m/s, and a fruit travels the 290~mm finger length in about 1.7~s. One encoder count then corresponds to a rotation of 0.18\textdegree{} for a 95~mm fruit and 0.33\textdegree{} for a 51~mm fruit. Because $r_{p}$ appears in the numerator of both Eqs.~\eqref{eq:beltspeed} and \eqref{eq:resolution}, a larger pulley would shorten the transfer but increase the rotation per count in the same proportion.

Table~\ref{tab:design} lists the design values obtained in Sections~\ref{sec:opening} to \ref{sec:beltdrive}. The opening gap is set by the largest fruit, and the angle at which the fingers first touch a fruit then follows from its size and the contact distance. Between the gripping force limit and the friction needed to twist the smallest fruit, Eq.~\eqref{eq:window} bounds the contact distance, and at the adopted value each finger presses with less than half of the allowable force, while the wrist drive supplies about seven times the detachment torque. The width of the gripping surface keeps the whole contact area on the belts, which limits the peak pressure on the fruit. Once the fruit is held, the belt kinematics provide the transfer and reorientation modes, and the belt drive determines the transfer time and the rotation per encoder count. The design values in Table~\ref{tab:design} were used to build the prototype described in Section~\ref{sec:prototype}.

\begin{table*}[t]
\caption{Design parameters of the finger and belt mechanism.}
\label{tab:design}
\centering\footnotesize
\begin{tabular}{@{}llll@{}}
\toprule
Parameter & Symbol & Value & Relation \\
\midrule
Opening gap & $G_{0}$ & 100~mm (clearance 5~mm) & Eq.~\eqref{eq:gap-min} \\
Contact angle range & $\theta_{c}$ & 0.5\textdegree{} to 5.0\textdegree{} & Eq.~\eqref{eq:contact-angle} \\
Servo rated torque & $\tau_{s}$ & 1.864~N$\cdot$m & Eq.~\eqref{eq:normal-force} \\
Maximum normal force per finger & $F_{n}$ & 6.63~N (43\% of $F_{b}$ = 15.35~N) & Eqs.~\eqref{eq:normal-force}, \eqref{eq:dmin} \\
Wrist holding torque & $\tau_{w}$ & 1.80~N$\cdot$m ($7T_{c}$, $T_{c}$ = 0.257~N$\cdot$m) & Eq.~\eqref{eq:twist} \\
Foam--fruit friction coefficient & $\mu$ & 0.76 $\pm$ 0.01 & Tilt test \\
Friction coefficient needed for twisting & $\mu$ & 0.41 to 0.76 & Eq.~\eqref{eq:twist} \\
Friction coefficient needed for holding & $\mu$ & up to 0.23 & Eq.~\eqref{eq:hold} \\
Contact distance / finger length & $d$ / $L_{f}$ & 281~mm / 290~mm & Eq.~\eqref{eq:window} \\
Belt speed / transfer time & $v_{b}$ / $t_{\mathit{tr}}$ & 0.17~m/s / 1.7~s & Eqs.~\eqref{eq:beltspeed}, \eqref{eq:transfer} \\
Rotation per encoder count & $\Delta\theta_{\mathit{enc}}$ & 0.18\textdegree{} to 0.33\textdegree{} & Eq.~\eqref{eq:resolution} \\
\bottomrule
\end{tabular}
\end{table*}

\subsection{Prototype and test platform}
\label{sec:prototype}

\begin{figure*}[t]
\centering
\includegraphics[width=\textwidth]{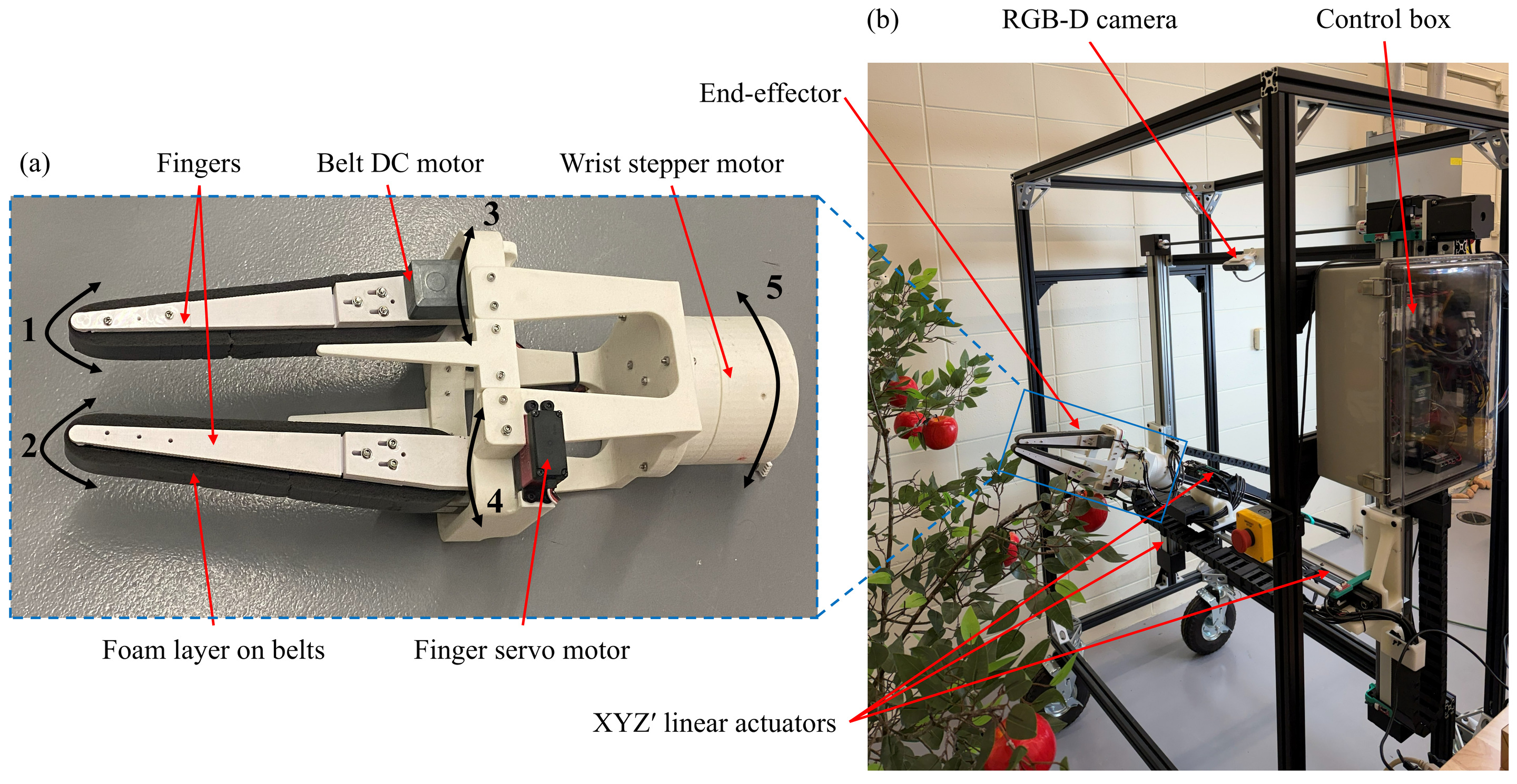}
\caption{Prototype and test platform. (a) Fabricated two-finger end-effector with its main components and five degrees of freedom. (b) Integrated platform in front of the test canopy, with the XYZ$^\prime$ arm, the end-effector (outlined), the RGB-D camera and the control box.}
\label{fig:prototype}
\end{figure*}

Fig.~\ref{fig:prototype}a shows the fabricated end-effector, in which each finger is a tapered PLA body, 290~mm long, 46~mm high and 36~mm wide, printed on a Prusa MK4S. Along the inner face of each finger, four GT2 timing belts, each 6~mm wide, run side by side to form the 24~mm wide gripping surface selected in Section~\ref{sec:width}, and the belts are covered with an 8~mm layer of sponge rubber foam that contacts the fruit. A JGY-370 DC motor with an encoder drives the four belts of each finger together through a 16~mm radius pulley, and a DS3218MG servo at the base of each finger sets its closing angle independently. Both fingers are mounted on a common frame, which is rotated about the end-effector axis by the wrist, a NEMA 17 stepper motor with a 5:1 planetary gearbox. The end-effector therefore has five actuated degrees of freedom, numbered 1 to 5 in Fig.~\ref{fig:prototype}a. Motions 1 and 2 are those of the two belt drives, which reorient the held fruit when the belts move in opposite directions and transfer the fruit toward the finger bases when both belts move in the same direction. Motions 3 and 4 are the rotations of the two fingers about their servo shafts, by which the fingers close on the fruit and open again. Motion 5 is the rotation of the wrist, which turns the whole end-effector to align the fingers with the fruit before gripping and to twist the fruit off after gripping.

The end-effector was mounted on a three-axis linear arm built by igus to the requirements of this study (Fig.~\ref{fig:prototype}b), in which the X axis is horizontal, the Y axis is vertical and the Z$^\prime$ axis carries the end-effector toward the canopy at an upward inclination of 30\textdegree{}. The axis was inclined because most apples hang below the branch that carries them, and this branch is the main collision risk for an end-effector that approaches horizontally~\cite{ref41}. Laboratory tests by Zhao et al.~\cite{ref41} support an approach from below, as upward angles of 21\textdegree{}, 43\textdegree{} and 64\textdegree{} all gave more successful picks than a horizontal approach, with the highest success at 43\textdegree{}. A steeper axis, however, leaves less of its stroke as horizontal reach into the canopy, with 73\% at 43\textdegree{} compared with 87\% at 30\textdegree{}, so the smaller inclination was used.

Although the inclined Z$^\prime$ axis is not perpendicular to the Y axis, which means that the arm is not a standard Cartesian arm, its kinematics remain simple, because all three axes are linear and the position of the end-effector follows directly from their travel. The workspace can therefore be obtained from the strokes of the belt-driven axes, which are 780~mm in X, 900~mm in Y and 700~mm along Z$^\prime$. Owing to the inclination, the Z$^\prime$ stroke gives a depth of 606~mm and adds 350~mm to the vertical travel of the Y axis, so the workspace is 780~mm wide and 606~mm deep, with a total height of 1250~mm. The same inclination also enters the wrist command of Eq.~\eqref{eq:wrist}, since the wrist axis is parallel to the Z$^\prime$ axis. For the canopy picking test (Section~\ref{sec:canopymethod}), an RGB-D camera was mounted on the upper part of the frame, facing the canopy, to locate the fruit within this workspace. All actuators of the arm and the end-effector were coordinated by an ATmega2560 microcontroller in the control box on the side of the frame.

\subsection{Experiments}
\label{sec:experiments}

Three tests were carried out to evaluate the end-effector against the functions defined in Section~\ref{sec:requirements}. The grip stability test compared the measured holding angles with the geometry of Section~\ref{sec:opening}, the orientation test measured how closely opposite belt motion rotated a held fruit and how accurately the wrist aligned the end-effector with a fruit before gripping, and the canopy picking test compared continuous pick-and-transfer with conventional pick-and-place operation.

\subsubsection{Grip stability}
\label{sec:gripmethod}

The grip stability test determined the smallest finger angle at which a fruit was held without slipping, both while it was twisted and after its stem had come free, so that these angles could be compared with the geometry of Section~\ref{sec:opening}. Seven fruits of each of the six types were used, giving 42 fruits in total, and the diameter of each fruit was measured with a digital caliper in two perpendicular directions and averaged before its mass was recorded. Because the fruits were commercially purchased, they had short cut stems and no natural abscission layer, and their detachment from a plant could not be reproduced in the laboratory. Each fruit was instead attached to a flanged silicone rubber stopper with a central through-hole, into which its stem was pushed, and the stopper was fixed to a stand so that the fruit hung between the distal ends of the open fingers. The stem pointed approximately along the end-effector axis, so the fingers could close on opposite sides of the fruit without wrist alignment or belt-driven reorientation. The stopper gave the same holding condition for all fruit types, and stoppers of the same type were later fixed to the branches in the canopy test (Section~\ref{sec:canopymethod}).

\begin{figure*}[t]
\centering
\includegraphics[width=0.72\textwidth]{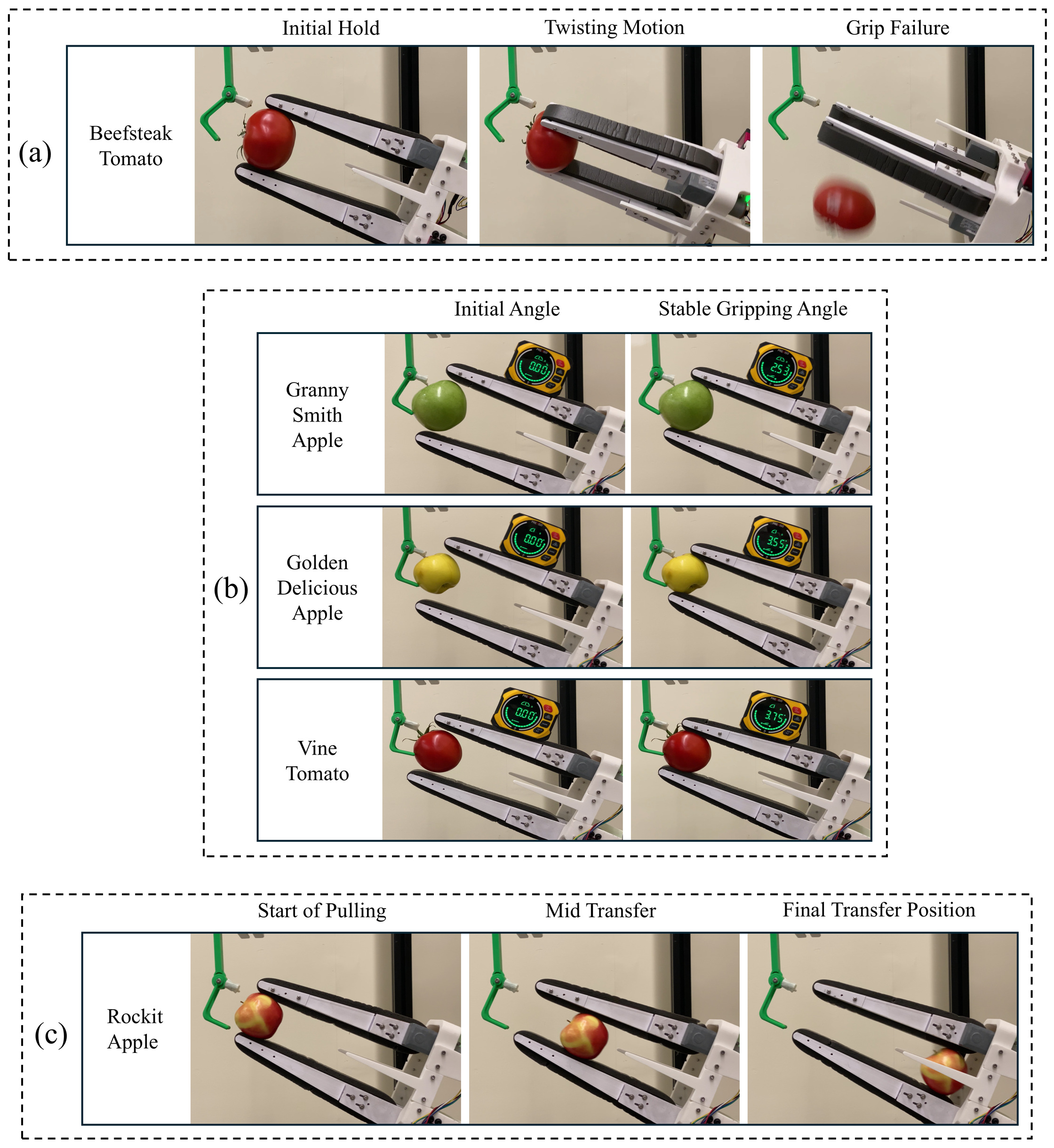}
\caption{Grip stability test. (a) Grip failure of a Beefsteak tomato below the stable angle: initial hold, twist and slip. (b) Initial and stable gripping angles for representative fruit types. (c) Inward transfer of a Rockit apple at the stable gripping angle.}
\label{fig:griptest}
\end{figure*}

With the fruit in place, both fingers were closed symmetrically in small increments of the servo command. After each increment, the finger angle was read with a digital angle gauge (resolution 0.01\textdegree{}) placed on the top surface of the finger and zeroed at the open position. The gauge reading was used rather than the commanded angle, because the foam compressed against the fruit and resisted further closing, so the fingers did not always reach the commanded position. The measured angle therefore included the compression of the foam, which is accounted for by Eq.~\eqref{eq:stable-angle}. At each angle, the wrist twisted the fruit until its stem came out of the stopper and then continued to rotate the end-effector to 90\textdegree{} from its initial position, where the fingers lay side by side in a horizontal plane and the weight of the released fruit acted along the contact surfaces, as in Eq.~\eqref{eq:hold}. If the angle was too small, the fruit slipped in the grip during the twist or fell out in the rotated position (Fig.~\ref{fig:griptest}a), and it was reattached to the stopper, and the fingers were closed by a further increment before the test was repeated. The smallest angle at which the fruit was released from the stopper and remained held without slipping in the rotated position was recorded as the stable gripping angle (Fig.~\ref{fig:griptest}b).

At the stable gripping angle, both belts were driven in the same direction to transfer the fruit along the fingers (Fig.~\ref{fig:griptest}c), and the transfer was counted as complete if the fruit reached the base of the fingers without slipping back or falling.

\subsubsection{In-hand reorientation and wrist alignment}
\label{sec:orientmethod}

Whereas the grip stability test examined how real fruit of different types were held, the orientation test examined how the tilt $\theta_{X}$ and the rotation $\theta_{Z}$ described in Section~\ref{sec:kinematics} were corrected. For the tilt $\theta_{X}$, the test measured how closely opposite belt motion rotated a held fruit about the X axis when a given rotation was commanded. In each reorientation trial, the fruit hung by its stem and was tilted by the belts, so the stem bent repeatedly over the series of trials. In preliminary trials with purchased apples, the stem loosened or separated from the fruit after a few tilts, so a fruit could not be kept for a complete series, and replacing it partway through would have introduced differences in size, shape and surface between trials. A single artificial apple with a diameter of about 95~mm and a slightly compliant surface was therefore used in all trials, and its size placed it at the upper end of the target range. With the size, shape and surface of the fruit held constant, the differences between trials reflected only the commanded deviation, so the test evaluated the belt mechanism itself. The apple was hung from an adjustable fixture through a semi-flexible connector, which kept the stem attached while allowing the fruit to tilt with the belts.

The orientation of the apple was set and read with a circular 2D protractor that was designed for this test (Fig.~\ref{fig:misalignment}a). The protractor is an open ring, through which the whole fruit can be seen, with a scale graduated in 1\textdegree{} from 0\textdegree{} to 90\textdegree{} on both sides of the zero mark. An adjustable holder connects the ring to the fixture that carries the apple, so the ring could be placed close to the fruit in the plane in which the rotation was measured, which is the plane of the side view for the tilt $\theta_{X}$. The angle was read where a reference line drawn on the fruit met the scale. Such a direct reading was sufficient because the test required only the orientations before and after each rotation. A camera, in contrast, would have had to estimate the tilt of a nearly spherical fruit from its image, which depends on calibration, viewing angle and perspective and would have introduced errors of its own. With the 1\textdegree{} graduation of the scale, each measured rotation could differ from the true rotation by up to 1\textdegree{}, and this reading error is taken into account when the results are interpreted in Section~\ref{sec:orientresults}.

Initial deviations $\theta_{X}$ from 10\textdegree{} to 30\textdegree{} in steps of 5\textdegree{} were tested, and each was repeated five times. Due to the 1\textdegree{} resolution of the 2D protractor, the lower limit was set at 10\textdegree{}, so that the reading error remained no more than one tenth of the rotation. At the other end of the range, preliminary trials showed that beyond 30\textdegree{} the stem could no longer bend enough to follow the rotation, so the fruit, and with it the end-effector, had to be moved by the arm, and deviations above 30\textdegree{} were therefore left outside the scope of this study. In every trial, the fruit was first set to the required deviation and gripped, after which the encoder target of each belt motor was calculated from Eq.~\eqref{eq:encoder} with $s = 1$. This target served as the set point of a PID position loop, which drove the two belts in opposite directions until both targets were reached. Once the belts stopped, the final orientation was read against the protractor in the same way as the initial one, so that the achieved rotation could be compared with the commanded rotation. Because the target assumed no slip between the belts and the fruit, the ratio of the achieved to the commanded rotation gave a direct estimate of the slip factor $s$.

For the rotation $\theta_{Z}$, the test measured how closely the wrist aligned the end-effector with the fruit before gripping. The same artificial fruit fixture and protractor were used, but the protractor was moved in front of the end-effector, into the plane of the front view, with its zero mark on the end-effector orientation line. The fruit was set at angles $\theta_{Z}$ from 30\textdegree{} to 55\textdegree{} in steps of 5\textdegree{}, so the rotation required in the front view, $\theta_{\mathit{rZ}} = 90^{\circ} - \theta_{Z}$, decreased from 60\textdegree{} to 35\textdegree{}, and each angle was repeated five times. In every trial, the wrist turned the open end-effector while the apple remained stationary. Once the wrist stopped, the rotation of the end-effector orientation line was read against the protractor and compared with $\theta_{\mathit{rZ}}$. Because the rotation was read in the front view and the wrist angle itself was not recorded, the test evaluated the final alignment of the end-effector rather than the wrist command of Eq.~\eqref{eq:wrist}.

\subsubsection{Continuous and non-continuous picking in a canopy}
\label{sec:canopymethod}

The grip and orientation tests examined the end-effector on a single fruit, whereas the canopy test examined how continuous transfer changed the time needed to pick several fruits in succession. It compared the continuous pick-and-transfer mode with a conventional pick-and-place mode on the same fruit layouts. The test canopy consisted of a real tree trunk and branches fitted with artificial foliage, to which five apples were attached through flanged silicone rubber stoppers of the type used in Section~\ref{sec:gripmethod}. As each layout was picked once in each mode, every stem had to be twisted out of its stopper and pushed back in for the next run, and a natural stem would not have withstood this repeated reinsertion. Replacing a real fruit with another during the series would then have changed the fit of the stem in the stopper from run to run, and with it the twist time, so the differences between the modes would no longer have reflected continuous transfer alone. Artificial apples were therefore used, which kept the stem fit identical in every run, while the ability of the end-effector to grip and hold real fruit had already been established in the grip stability test (Section~\ref{sec:gripmethod}). Fruit positions were obtained from an Intel RealSense D455f RGB-D camera with a YOLOv8n object detector, whose training images included 210 images taken in the laboratory. On a test set of 60 images, the detector reached a precision of 0.97, a recall of 0.93 and an F1 score of 0.95. Each detected position was then transformed from the camera frame to the arm frame. Over 10 test points, the mean absolute difference between the transformed position and the position measured with the arm was 0.32~mm in X, 7.80~mm in Y and 4.50~mm in Z. As this study evaluated the belt-driven end-effector rather than the vision system, the detector served only to supply fruit positions to the arm, and no further evaluation of the vision system was carried out.

In continuous mode, the end-effector approached each detected fruit, gripped it and twisted its stem out of the stopper, after which both belts were driven in the same direction to carry the fruit along the fingers and out through the opening between the finger bases, and the arm then moved directly to the next target. In non-continuous mode, the same sequence was followed up to detachment, but the arm then returned to its home position to release the fruit before approaching the next target, as in a conventional pick-and-place system. Since the collection system lies outside the end-effector, no hose or chute was attached in either mode, and each fruit was allowed to drop once it had left the fingers. In both modes, the picking of a fruit was therefore complete when it was released from the end-effector, so the two modes differed only in where and when this release took place. Neither mode used in-hand reorientation, so the comparison isolated the effect of continuous transfer on the picking time. Five layouts of the five apples were tested, and both modes were run on each layout before the apples were moved, so that each pair of runs shared identical fruit positions. For every run, the total time was recorded from the moment the arm left its home position until it had returned there after the last fruit was released, together with the outcome of each picking attempt, and the first layout was recorded on video from a side view and from the camera view.

\subsubsection{Statistical analysis}
\label{sec:statistics}

Results are reported as mean $\pm$ standard deviation unless stated otherwise, and a significance level of 0.05 was used for all tests. In the grip stability test, the stable gripping angles of the six fruit types, with seven fruits per type, were compared by one-way analysis of variance (ANOVA) followed by Tukey's HSD test, after normality and homogeneity of variance had been checked with the Shapiro-Wilk and Levene's tests. Because larger fruit were expected to need a smaller finger angle, the same angles were also regressed on fruit diameter, and analysis of covariance (ANCOVA) with diameter as the covariate tested whether this relation differed between apples and tomatoes. Linear regression was also used for the belt-driven reorientation, where the slip factor $s$ in Eq.~\eqref{eq:dtheta} was estimated from all 25 trials as the slope of the achieved against the commanded rotation through the origin, with a 95\% confidence interval from 5000 bootstrap resamples. The final deviation was then regressed on the initial deviation to check whether the residual error increased with larger corrections. For the wrist alignment, the error of each trial was calculated as the difference between the measured and required rotations of the end-effector in the front view, and the errors were summarized as the mean absolute error over the 30 trials. In the canopy test, the continuous and non-continuous modes were run on the same five layouts, so their total times were compared by a paired t-test. All analyses were performed in R (version 4.6.0).

\section{Results and discussion}
\label{sec:results}

\subsection{Grip stability and the grip geometry}
\label{sec:gripresults}

All 42 fruits were held securely once the stable gripping angle was reached, and each remained in the grip during the 90\textdegree{} rotation and completed the inward transfer without slipping back or falling. The stable gripping angle differed significantly among the six fruit types (one-way ANOVA, $F$(5, 36) = 58.26, $p$ $<$ 0.001), and Tukey's test separated them into three groups (Table~\ref{tab:grip}). The two largest types, Beefsteak tomatoes and Granny Smith apples, required the smallest angles, while the two smallest, Rockit apples and Vine tomatoes, required the largest. Since two of the three groups each contained one apple and one tomato type, the angle followed fruit size rather than crop. The analysis of covariance confirmed that size, rather than crop, determined the angle: crop had no significant effect once diameter was included ($p$ = 0.36), and the slope did not differ between apples and tomatoes ($p$ = 0.17).

\begin{table}[t]
\caption{Stable gripping angle of the tested fruit types and their grouping by Tukey's HSD test}
\label{tab:grip}
\centering\footnotesize\setlength{\tabcolsep}{3.5pt}
\begin{tabular}{@{}lcccc@{}}
\toprule
Fruit type & \shortstack{Diameter\\ (mm)} & \shortstack{Mass\\ (g)} & \shortstack{Stable gripping\\angle (\textdegree{})} & Group \\
\midrule
Granny Smith apple & 78 to 86 & 209 to 254 & 2.64 $\pm$ 0.09 & a \\
Gala apple & 69 to 80 & 155 to 222 & 3.13 $\pm$ 0.19 & b \\
Golden Delicious apple & 67 to 73 & 138 to 162 & 3.43 $\pm$ 0.22 & b \\
Rockit apple & 51 to 62 & 69 to 117 & 4.29 $\pm$ 0.29 & c \\
Vine tomato & 63 to 70 & 140 to 180 & 3.88 $\pm$ 0.30 & c \\
Beefsteak tomato & 79 to 95 & 214 to 311 & 2.29 $\pm$ 0.39 & a \\
\bottomrule
\end{tabular}
\par\smallskip
\begin{minipage}{\columnwidth}\footnotesize One-way ANOVA: $F$(5, 36) = 58.26, $p$ $<$ 0.001. Fruit types sharing a letter do not differ significantly (Tukey's HSD, $p$ $>$ 0.05).\end{minipage}
\end{table}

\begin{figure*}[t]
\centering
\includegraphics[width=0.88\textwidth]{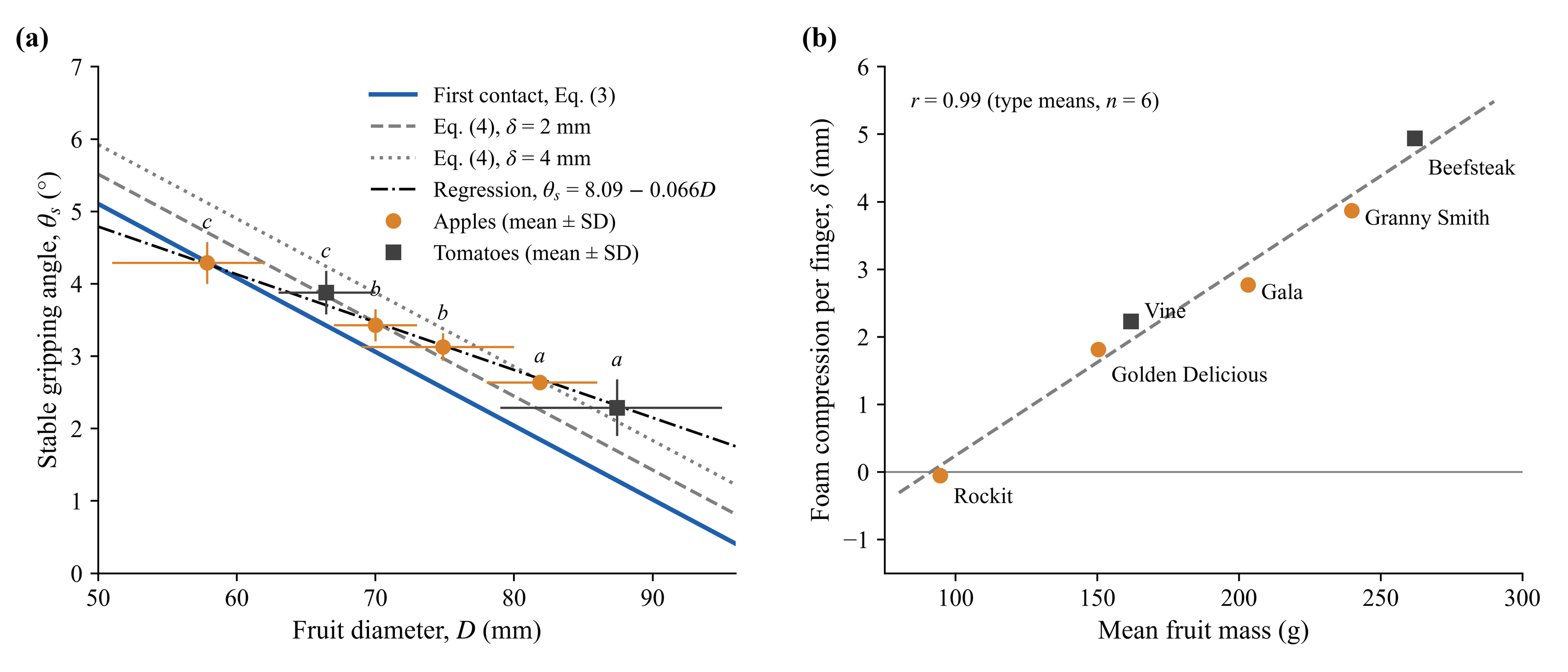}
\caption{Grip stability results compared with the grip geometry. (a) Mean stable gripping angle ($\pm$ SD) of each fruit type plotted at its mean diameter, with the diameter range shown by horizontal bars, the Tukey groups, the first-contact angle from Eq.~\eqref{eq:contact-angle}, Eq.~\eqref{eq:stable-angle} for foam compressions of 2 and 4~mm, and the linear regression fitted to all 42 fruits. (b) Foam compression per finger inferred from Eq.~\eqref{eq:stable-angle} at the mean angle and mean diameter of each fruit type, plotted against the mean fruit mass, with a least-squares fit to the six type means.}
\label{fig:gripresults}
\end{figure*}

Across all 42 fruits, the stable gripping angle decreased linearly with diameter, $\theta_{s} = 8.09 - 0.066D$ ($R$$^2$ = 0.895, $p$ $<$ 0.001; 95\% confidence interval of the slope $-$0.073 to $-$0.059\textdegree{} per millimeter), where $\theta_{s}$ is in degrees and $D$ in millimeters. This slope is shallower than the 0.10\textdegree{} per millimeter given by Eq.~\eqref{eq:contact-angle} for first contact (Fig.~\ref{fig:gripresults}a), so the angle added beyond first contact grows with fruit size. Inverting Eq.~\eqref{eq:stable-angle} at the mean angle and mean diameter of each type expresses this added closing as a foam compression per finger, which rises from about 1.8~mm for Golden Delicious apples to 4.9~mm for Beefsteak tomatoes (Fig.~\ref{fig:gripresults}b), within the 8~mm foam depth. Rockit apples, the smallest and lightest fruit, were held almost exactly at the first-contact angle, with an inferred compression close to zero.

The inferred compression increased with fruit mass ($r$ = 0.99 across the type means), which agrees with the holding condition of Eqs.~\eqref{eq:normal-force} and \eqref{eq:hold}, since heavier fruit need a larger normal force, and therefore more compression, once their weight acts along the contact surfaces in the rotated position. Because every fruit was attached through the same stopper, the stable angle in this test appears to have been set mainly by the holding condition of Eq.~\eqref{eq:hold}, while twisting against the detachment torque of fruit on the tree is covered by the friction analysis of Section~\ref{sec:friction}. Diameter and mass rose together in this data set ($r$ = 0.98), and adding mass did not improve the regression ($p$ = 0.59), so diameter remains the more practical predictor. As diameter could be estimated by the camera before gripping, the closing angle for a given fruit could be set in advance from the regression.

\subsection{In-hand reorientation and wrist alignment}
\label{sec:orientresults}

\begin{figure*}[t]
\centering
\includegraphics[width=0.97\textwidth]{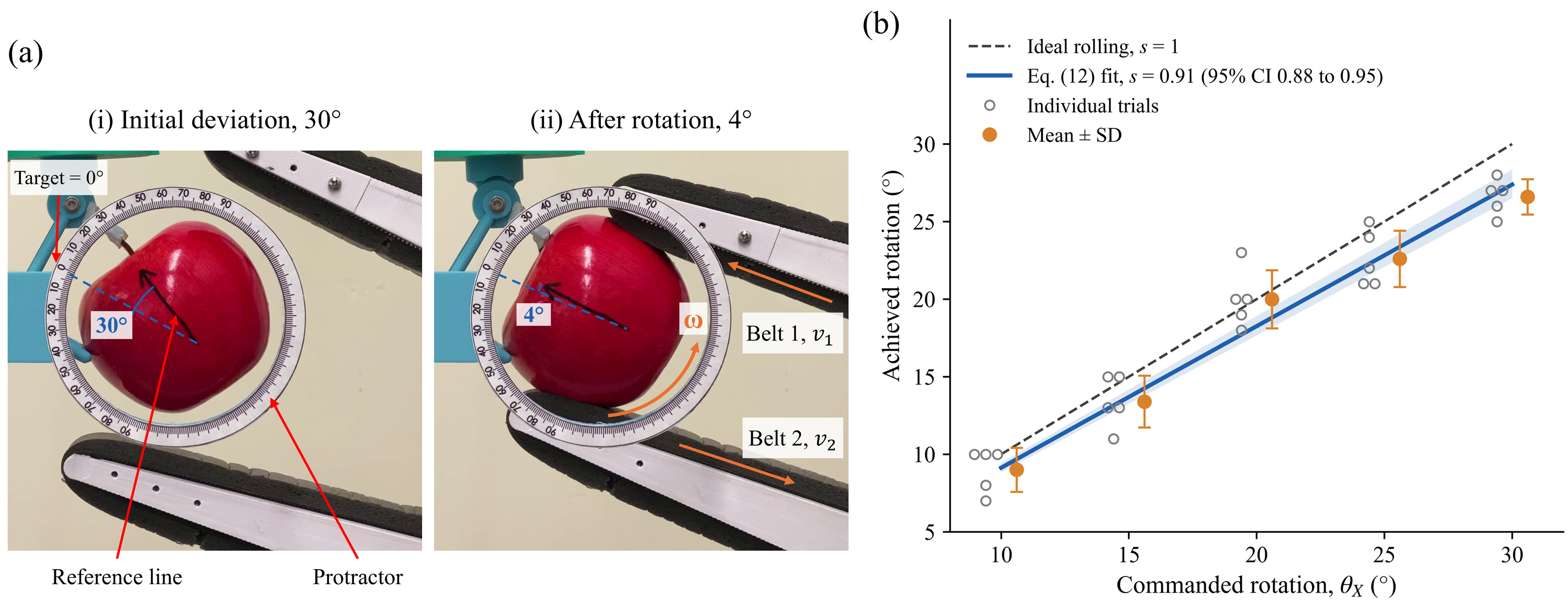}
\caption{Belt-driven reorientation results. (a) Reorientation of a fruit tilted by 30\textdegree{}. (b) Achieved against commanded rotation for the 25 trials, with the fit of Eq.~\eqref{eq:dtheta} and its 95\% bootstrap confidence band.}
\label{fig:reorientation}
\end{figure*}

In the belt-driven reorientation trials, opposite motion of the two belts reduced the tilt $\theta_{X}$ of the held fruit in all 25 trials, while the arm and wrist remained stationary. A representative trial at 30\textdegree{} is shown in Fig.~\ref{fig:reorientation}a, where belt 1 moved toward the finger tips and belt 2 toward the base, and the fruit ended with a final deviation of 4\textdegree{}. Because the fruit was rotated by the same belts that grip the fruit and later transfer it, no additional actuator was needed to correct the orientation of the held fruit.

Beyond this single trial, the achieved rotation followed the commanded rotation closely at every initial deviation (Fig.~\ref{fig:reorientation}b). Fitting Eq.~\eqref{eq:dtheta} through the origin gave an effective slip factor of 0.91 (95\% bootstrap confidence interval 0.88 to 0.95), meaning that the fruit turned by about 91\% of the rotation expected for ideal rolling. The ratio of achieved to commanded rotation was 0.89 or 0.90 at four of the five initial deviations (Table~\ref{tab:orientation}a), and the exception was 20\textdegree{}, where it reached 1.00 because the five trials there included the only one that passed the target. Even at this angle, the shortfall of about 1.8\textdegree{} expected from the fitted slip factor lay within one standard deviation of the measured mean, so a single slip factor described the whole range tested. With the slip factor known, the encoder target needed to correct a given deviation follows from the fruit diameter and the constants of the belt drive through Eq.~\eqref{eq:encoder}, and the rotation does not have to be measured while the belts are moving.

The 9\% loss most likely came from slip and compliance at the contact between the foam and the fruit and from the resistance of the stem connector, and its effect was a small under-correction, with the fruit stopping short of the target in 16 of the 25 trials, ending at the target in eight and passing it in only one, by 3\textdegree{}. Because the loss scaled with the commanded rotation, the remaining error grew with the size of the correction, from a mean absolute final deviation of 1.0\textdegree{} at 10\textdegree{} to 3.4\textdegree{} at 30\textdegree{} (Table~\ref{tab:orientation}a), and the final deviation increased significantly with the initial deviation (slope 0.11\textdegree{} per degree, $p$ = 0.03). Taken over all 25 trials, the mean absolute final deviation was 1.9\textdegree{}, with 10 trials ending within the 1\textdegree{} reading resolution of the protractor (Section~\ref{sec:orientmethod}) and 15 within 2\textdegree{}. Since the under-correction was largely systematic, it could be compensated by using the measured slip factor in Eq.~\eqref{eq:encoder} instead of $s = 1$, which would increase the commanded belt travel by about 10\%, and this compensation remains to be evaluated.

In the wrist alignment trials, the end-effector was turned before the fingers closed, to bring the end-effector orientation line perpendicular to the orientation line of the stationary fruit. Over all 30 trials, the measured rotation differed from the required rotation $\theta_{\mathit{rZ}}$ by a mean absolute error of 0.8\textdegree{} (Table~\ref{tab:orientation}b), with 26 trials ending within the 1\textdegree{} reading resolution of the protractor and no error larger than 2\textdegree{}. The mean error at each angle lay between $-$0.8\textdegree{} and 0.0\textdegree{}, which shows that the end-effector tended to stop slightly short of the required rotation. Unlike the final deviation of the belt-driven reorientation, however, this shortfall did not grow with the size of the rotation.

\begin{table}[t]
\caption{Orientation test results: (a) belt-driven reorientation about the X axis and (b) wrist alignment about the Z axis (five trials per angle).}
\label{tab:orientation}
\centering\footnotesize\setlength{\tabcolsep}{4pt}
(a) Belt-driven reorientation\par\smallskip
\begin{tabular}{@{}ccc@{}}
\toprule
\shortstack{Initial deviation\\$\theta_{X}$ (\textdegree{})} & \shortstack{Achieved\\rotation (\textdegree{})} & \shortstack{Mean absolute final\\deviation (\textdegree{})} \\
\midrule
10 & 9.0 $\pm$ 1.4 & 1.0 \\
15 & 13.4 $\pm$ 1.7 & 1.6 \\
20 & 20.0 $\pm$ 1.9 & 1.2 \\
25 & 22.6 $\pm$ 1.8 & 2.4 \\
30 & 26.6 $\pm$ 1.1 & 3.4 \\
All & & 1.9 \\
\bottomrule
\end{tabular}
\par\medskip
(b) Wrist alignment\par\smallskip
\begin{tabular}{@{}cccc@{}}
\toprule
\shortstack{Fruit angle\\$\theta_{Z}$ (\textdegree{})} & \shortstack{Required rotation\\$\theta_{\mathit{rZ}}$ (\textdegree{})} & \shortstack{Measured\\rotation (\textdegree{})} & \shortstack{Mean absolute\\error (\textdegree{})} \\
\midrule
30 & 60 & 59.8 $\pm$ 0.8 & 0.6 \\
35 & 55 & 54.8 $\pm$ 0.8 & 0.6 \\
40 & 50 & 49.2 $\pm$ 0.8 & 0.8 \\
45 & 45 & 44.2 $\pm$ 1.3 & 1.2 \\
50 & 40 & 39.4 $\pm$ 1.1 & 1.0 \\
55 & 35 & 35.0 $\pm$ 0.7 & 0.4 \\
All & & & 0.8 \\
\bottomrule
\end{tabular}
\end{table}

The higher accuracy of the wrist alignment can be explained by how the rotation is produced. The wrist stepper motor turns the end-effector through a planetary gearbox, with a resolution finer than 0.4\textdegree{} per full step, whereas the belts turn the fruit through friction at the foam surface, where part of the commanded rotation is lost to slip. Belt-driven reorientation is nevertheless needed, because the wrist cannot change the tilt $\theta_{X}$ (Section~\ref{sec:kinematics}). Wrist alignment prepares a symmetric grip before the fingers close, while belt-driven reorientation corrects the orientation of a fruit that is already held, which static finger surfaces cannot do. In the reorientation and wrist alignment trials, the fruit orientation was set manually, because the test evaluated the mechanism, whereas in operation $\theta_{X}$ or $\theta_{Z}$ would be supplied to the end-effector together with the fruit position.

\subsection{Continuous and non-continuous picking in a canopy}
\label{sec:canopyresults}

\begin{figure*}[t]
\centering
\includegraphics[width=0.83\textwidth]{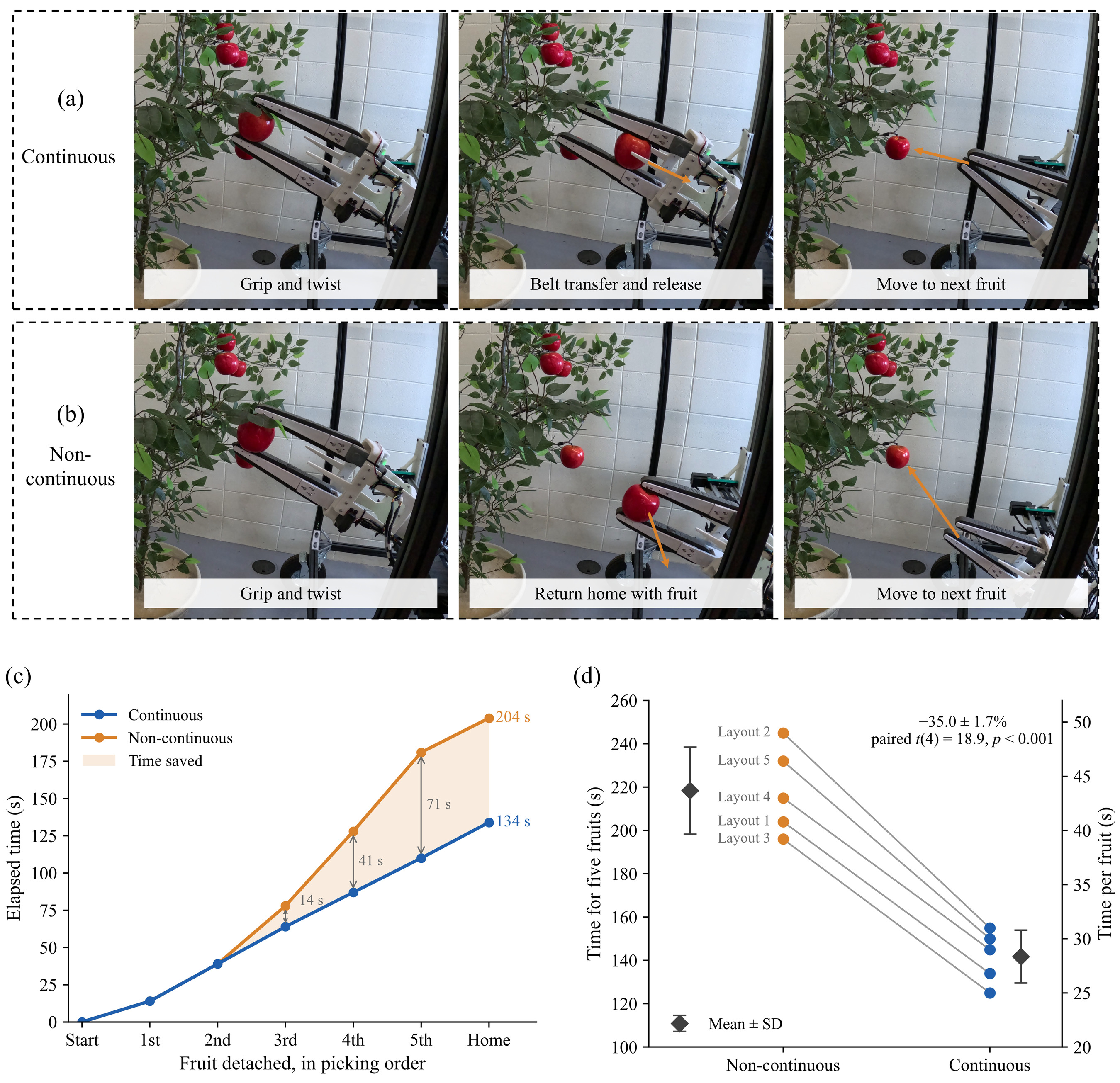}
\caption{Canopy picking test. (a) Continuous mode on the first layout: grip and twist, belt transfer and release, and move to the next fruit. (b) Non-continuous mode on the same layout: grip and twist, return home with the fruit, and move to the next fruit. (c) Elapsed time at each detachment on the first layout, with the time saved shaded. (d) Total time for five fruits on each layout, numbered as in Table~\ref{tab:picking}, with the mean $\pm$ SD of each mode.}
\label{fig:canopy}
\end{figure*}

The two picking modes differed only in what happened after the fruit had been detached by twisting. In continuous mode, the belts carried the detached fruit along the fingers and released it through the opening between the finger bases without any return of the arm, after which the arm moved directly to the next target (Fig.~\ref{fig:canopy}a). Non-continuous mode instead required the arm to carry each fruit back to its home position and release it there before approaching the next one (Fig.~\ref{fig:canopy}b). Continuous transfer therefore added a belt transfer of about 1.7~s (Eq.~\eqref{eq:transfer}) to each pick, but in exchange it removed the return to the home position and back that every pick in non-continuous mode included.

Within a single run, the time saved by continuous mode accumulated from one fruit to the next. On the first layout, the first two fruits were detached at the same times in both modes, at 14~s and 39~s, because the second fruit lay close to the home position and could be reached quickly whether the previous fruit had been transferred by the belts or carried back to the home position (Fig.~\ref{fig:canopy}c). From the third fruit onward, the remaining fruits lay farther from the home position, so each return in non-continuous mode took longer, and the time saved by continuous mode grew from 14~s at the third fruit to 41~s at the fourth and 71~s at the fifth. As a result, the run was completed in 134~s in continuous mode compared with 204~s in non-continuous mode. The same pattern held on all five layouts (Table~\ref{tab:picking} and Fig.~\ref{fig:canopy}d), where the five fruits were harvested in 141.8 $\pm$ 12.2~s in continuous mode and in 218.4 $\pm$ 20.1~s in non-continuous mode, a reduction of 35.0 $\pm$ 1.7\% (paired t-test, $t$(4) = 18.9, $p$ $<$ 0.001). Since the fruit positions differed between layouts while the reduction varied only from 32.6\% to 36.7\%, the saving can be attributed to the change in the picking cycle rather than to a particular arrangement of the fruits. Per fruit, the mean cycle time fell from 43.7~s to 28.4~s, raising the picking rate from 1.4 to 2.1 fruits per minute. This difference of about 15.3~s per fruit corresponds to the return to the home position and back, less the time of the belt transfer, and, as the growing gap on the first layout shows, it becomes larger for fruits farther from the release point.

\begin{table*}[t]
\caption{Canopy picking test: total time and picking outcome for five apples per layout.}
\label{tab:picking}
\centering\footnotesize
\begin{tabular}{@{}lccccc@{}}
\toprule
Layout & \shortstack{Continuous\\time (s)} & \shortstack{Continuous\\picked} & \shortstack{Non-continuous\\time (s)} & \shortstack{Non-continuous\\picked} & \shortstack{Time\\reduction (\%)} \\
\midrule
1 & 134 & 5/5 & 204 & 5/5 & 34.3 \\
2 & 155 & 4/5 * & 245 & 5/5 & 36.7 \\
3 & 125 & 5/5 & 196 & 5/5 & 36.2 \\
4 & 145 & 5/5 & 215 & 4/5 * & 32.6 \\
5 & 150 & 5/5 & 232 & 4/5 * & 35.3 \\
\midrule
Mean $\pm$ SD or total & 141.8 $\pm$ 12.2 & 24/25 & 218.4 $\pm$ 20.1 & 23/25 & 35.0 $\pm$ 1.7 \\
\bottomrule
\end{tabular}
\par\smallskip
\begin{minipage}{0.78\textwidth}\footnotesize Times and time reduction are given as mean $\pm$ SD, and picked fruits as totals over the five layouts. * One fruit not picked because the end-effector touched a neighboring branch while twisting the gripped fruit.\end{minipage}
\end{table*}

Apart from the picking time, the two modes gave similar picking success, with 24 of 25 fruits harvested in continuous mode and 23 of 25 in non-continuous mode (Table~\ref{tab:picking}). All three missed fruits had the same cause, as the end-effector touched a neighboring branch while twisting the gripped fruit and the detachment could not be completed. Because these failures occurred in both modes and before the transfer began, they were unrelated to continuous transfer, and they are discussed with the other operating limits in Section~\ref{sec:failures}.

\subsection{Failure modes and operating limits}
\label{sec:failures}

Only one type of failure occurred during operation of the end-effector, and it came from the twisting motion rather than from the belts. In the canopy test, three of the 50 picking attempts failed because the end-effector touched a neighboring branch while twisting the gripped fruit (Section~\ref{sec:canopyresults}). During detachment, the whole end-effector rotates about the twist axis, so its fingers and frame sweep a region around the fruit, and a branch inside that region stops the rotation before the fruit is released. Since the camera already measures depth around each target, this failure could be avoided by checking the clearance around the fruit before twisting and, where the clearance is too small, by reducing the twist angle or detaching the fruit by pulling or bending instead.

The grip itself, by contrast, held every fruit once the stable gripping angle had been reached. Slip occurred only at smaller angles during the incremental closing of the grip stability test (Fig.~\ref{fig:griptest}a), where the foam was compressed too little for the normal force to satisfy Eq.~\eqref{eq:hold}, and because the stable angle follows fruit diameter (Section~\ref{sec:gripresults}), the closing angle for a fruit of known size can be set beyond this point in advance.

Although no fruit slipped during twisting at the stable gripping angle, the design analysis shows which fruit would slip first. Because the friction needed to transmit the detachment torque rises as the fruit radius decreases (Eq.~\eqref{eq:twist}), the measured coefficient of 0.76 just meets the demand of a 51~mm fruit at the adopted contact distance, whereas a 95~mm fruit has about 1.9 times the required friction torque (Section~\ref{sec:friction}). This coefficient was measured on a single fruit surface, and other fruit, particularly those with wet or waxy skin, may give a lower value, in which case the smallest fruit would be the first to slip during twisting. Equation~\eqref{eq:window} shows how the design could be adapted to wet or waxy fruit, since the present normal force of 6.63~N, only 43\% of $F_{b}$, leaves room for a stronger servo, and a shorter contact distance or a foam with higher friction would also increase the available friction torque.

Belt-driven reorientation, in turn, was limited by its accuracy rather than by failure. Since the slip factor of 0.91 makes the remaining error proportional to the commanded rotation (Table~\ref{tab:orientation}a and Fig.~\ref{fig:reorientation}b), a larger correction would leave a larger error than the 3.4\textdegree{} measured at 30\textdegree{}, and because the factor was obtained for a single 95~mm fruit, it should be measured for other fruit types before it is used to set the encoder target. The range of correction was also bounded by the stem, which could not bend far enough to follow rotations beyond 30\textdegree{} (Section~\ref{sec:orientmethod}).

\subsection{Comparison with published end-effectors and limitations}
\label{sec:comparison}

Table~\ref{tab:comparison} places the present end-effector among recent harvesting end-effectors that include finger, suction and combined designs for strawberry, kiwifruit, cherry tomato and apple. Since these systems were evaluated in different settings, ranging from laboratory benches to greenhouses and orchards, the comparison is limited to how each design holds, detaches and handles the fruit rather than to success rate or cycle time, which are not normalized across crops and test conditions~\cite{ref25}. Detachment in the compared systems relies on cutting, rotation, pulling or a combination of these, and the twist used in the present study is a form of rotation. The main difference lies in what happens to the fruit while it is held. Every other design in the table holds the fruit on static surfaces, so any change in fruit orientation has to come from the arm or the wrist, and none of them reports reorienting the fruit inside the gripper. Handling after detachment is likewise passive, taking the form of a release from the fingers, a drop onto a catching panel, a conveyor feeding a sorter, or collection into a container carried by the gripper. By driving its contact surfaces, the present end-effector rotates the held fruit and carries it to the rear of the fingers for release, so both reorientation and transfer are performed by the same belts that hold the fruit.

\begin{table*}[t]
\caption{Comparison of the present end-effector with recent harvesting end-effectors.}
\label{tab:comparison}
\centering\footnotesize\setlength{\tabcolsep}{4pt}
\newcolumntype{L}[1]{>{\raggedright\arraybackslash}p{#1}}
\begin{tabular}{@{}L{23mm}L{20mm}L{28mm}L{23mm}L{19mm}L{20mm}L{33mm}@{}}
\toprule
Study & Test environment & End-effector type & Detachment method & Holding surface & In-hand reorientation & Fruit handling after detachment \\
\midrule
Xiong et al.~\cite{ref35} & Field & Cable-driven finger gripper & Peduncle cutting & Static & Not reported & Collected into a fruit container carried by the gripper \\
Au et al.~\cite{ref34} & Orchard & Sheath with beak-like shutter & Rotation, then retraction & Static & Not reported & Not reported \\
Gao et al.~\cite{ref12} & Greenhouse & Pneumatic clamping finger & Rotation & Static & Not reported & Released from the fingers \\
Lu et al.~\cite{ref38} & Laboratory and orchard & Silicone vacuum cup & Bend and pull & Static & Not reported & Dropped onto a catching panel and conveyed \\
Liu et al.~\cite{ref42} & Orchard & Vacuum suction cup & Rotation and pull & Static & Not reported & Conveyed to an in-field sorter \\
Velasquez et al.~\cite{ref17} & Laboratory and orchard & Suction cups with three cam-driven fingers & Pull-back & Static & Not reported & Not reported \\
Present study & Laboratory & Two-finger gripper with driven belts & Twist-off by wrist rotation & Actively driven belts & Belt-driven rotation & Carried along the belts and released through the finger bases, without a return of the arm \\
\bottomrule
\end{tabular}
\end{table*}

The study also has limitations that define the next steps. All tests were carried out in the laboratory, and since the fruit in the grip and canopy tests was held by a silicone rubber stopper rather than a natural stem junction, detachment from the tree was covered by the friction analysis rather than reproduced experimentally. Field trials on real trees are therefore needed to confirm picking performance under natural variation in occlusion, lighting, fruit orientation and stem strength. Such trials would also allow the friction coefficient and the slip factor, each of which was determined on a single fruit surface, to be measured across cultivars and skin conditions, so that the friction margin discussed in Section~\ref{sec:failures} and the encoder target of Eq.~\eqref{eq:encoder} can be set for the fruit actually being picked. In the orientation test, the tilt $\theta_{X}$ and the rotation $\theta_{Z}$ were examined separately, and a fruit deviated in $\theta_{X}$ and $\theta_{Z}$ at the same time was not tested. Correcting $\theta_{X}$ and $\theta_{Z}$ on the same fruit requires a coordinated sequence, because turning the wrist to remove $\theta_{Z}$ also turns the axis about which the belts rotate the fruit. Future work will develop this sequence and test the detachment of an aligned fruit by opposite belt motion. The effect of gripping and belt transfer on fruit quality was not evaluated in this study either, and it will be examined through a bruise assessment of harvested fruit. As for picking speed, the prototype cycle time of 28.4~s per fruit was not optimized and only five canopy layouts were tested, so the time saving is reported as a relative value on the same platform. A faster arm would shorten every cycle in both modes, but because the saving comes from removing the return to the home position, continuous transfer would still shorten the cycle wherever the release point lies away from the canopy.

\section{Conclusions}
\label{sec:conclusions}

This study presented a belt-type two-finger end-effector whose actively driven finger surfaces grip a fruit, rotate it in the hand and carry it to the rear of the fingers for release, so that the arm can continue to the next fruit without returning to a release point. A design analysis related the opening gap, contact distance, finger width, servo torque window, friction requirements and belt drive to the fruit size range, a published limit on gripping force and the torque needed for detachment, and the prototype built from this analysis was evaluated in grip, orientation and canopy picking tests.

In the grip tests on 42 apples and tomatoes of six types, the stable gripping angle decreased linearly with fruit diameter, with no difference between apples and tomatoes once diameter was accounted for. The mean angle of each fruit type lay at or above the predicted first-contact angle, and the inferred foam compression increased with fruit mass. Belt-driven reorientation rotated the held fruit with an effective slip factor of 0.91, which explains the small, systematic under-correction across the commanded angles and left a mean absolute final deviation of 1.9\textdegree{}. Before gripping, the wrist aligned the end-effector with a fruit leaning to the side, with a mean absolute error of 0.8\textdegree{}. When fruit was picked from a canopy with camera-based localization, continuous transfer reduced the time to harvest five fruits by 35.0\% compared with pick-and-place operation on the same platform, and the only failures, three in 50 attempts, came from contact with a neighboring branch during twisting.

These results show, as a laboratory proof of concept, that a single belt-driven mechanism can combine grasping, in-hand reorientation and continuous fruit transfer, and that its main dimensions can be selected from explicit design relations. The analysis also points to the features that limit the present design, namely the narrow friction margin for twisting off the smallest fruit, the slip in belt-driven rotation and the clearance needed around the end-effector during twisting. Future work will assess fruit damage after gripping and transfer, measure friction and slip across cultivars, combine wrist alignment with belt-driven reorientation for fruit deviated about the X and Z axes, and evaluate the end-effector on real trees in the field.

\section*{Acknowledgements}

This material is based upon work that is supported by the National Institute of Food and Agriculture, U.S. Department of Agriculture, Hatch project under accession number 159070. This publication is a contribution of the Mississippi Agricultural and Forestry Experiment Station, Mississippi State University. The authors would like to thank the members of the ARM in Farm laboratory, the Agricultural Autonomy Institute (AAI), and the Department of Agricultural and Biological Engineering at Mississippi State University for their support throughout this work.

\section*{Declaration of generative AI and AI-assisted technologies in the writing process}

Claude (Anthropic) was used during the preparation of this manuscript to improve its language and readability. The authors checked and revised the resulting text and take full responsibility for the content of this article.

\end{document}